\documentclass[letterpaper]{article}
\usepackage{aaai2027}
\usepackage[hyphens]{url}
\usepackage{graphicx}
\usepackage{natbib}
\usepackage{caption}
\usepackage{algorithm}
\usepackage{algorithmic}
\DeclareCaptionStyle{ruled}{labelfont=normalfont,labelsep=colon,strut=off}

\usepackage{amsthm}
\usepackage{enumitem}
\usepackage{amsmath}
\usepackage{amssymb}
\usepackage{booktabs}
\usepackage{multirow}
\usepackage{makecell}
\usepackage{colortbl}
\usepackage{adjustbox}
\usepackage{tikz}
\usepackage{wasysym}

\newcommand{\modelname}{FlowGFM}
\theoremstyle{definition}
\newtheorem{prop}{Proposition}

\definecolor{myred}{RGB}{234,131,121}
\definecolor{myblue}{RGB}{125,174,224}
\definecolor{mypurple}{RGB}{179,149,189}
\newcommand{\datasetlabel}[3]{%
  \begin{tikzpicture}%
    \raisebox{-0.028cm}{%
      \node[fill=#1!30, rounded corners=1.5pt, inner sep=1pt,
            text width=#2, text height=0.21cm, text depth=0.025cm,
            align=center] {\texttt{#3}};%
    }%
  \end{tikzpicture}%
}
\DeclareRobustCommand\cora{\datasetlabel{myblue}{0.5cm}{CR}}
\DeclareRobustCommand\citeseer{\datasetlabel{myblue}{0.5cm}{CS}}
\DeclareRobustCommand\pubmed{\datasetlabel{myblue}{0.5cm}{PM}}
\DeclareRobustCommand\arxiv{\datasetlabel{myblue}{1.1cm}{arXiv}}
\DeclareRobustCommand\home{\datasetlabel{mypurple}{0.88cm}{Home}}
\DeclareRobustCommand\tech{\datasetlabel{mypurple}{0.88cm}{Tech}}
\DeclareRobustCommand\wiki{\datasetlabel{myred}{0.88cm}{Wiki}}
\DeclareRobustCommand\Cora{\datasetlabel{myblue}{1.5cm}{CR}}
\DeclareRobustCommand\Citeseer{\datasetlabel{myblue}{1.5cm}{CS}}
\DeclareRobustCommand\Pubmed{\datasetlabel{myblue}{1.5cm}{PM}}
\DeclareRobustCommand\Arxiv{\datasetlabel{myblue}{1.5cm}{arXiv}}
\DeclareRobustCommand\Home{\datasetlabel{mypurple}{1.5cm}{Home}}
\DeclareRobustCommand\Tech{\datasetlabel{mypurple}{1.5cm}{Tech}}
\DeclareRobustCommand\Wiki{\datasetlabel{myred}{1.5cm}{Wiki}}
\DeclareRobustCommand\blue{\datasetlabel{myblue}{0.3cm}{~}}
\DeclareRobustCommand\purple{\datasetlabel{mypurple}{0.3cm}{~}}
\DeclareRobustCommand\red{\datasetlabel{myred}{0.3cm}{~}}

\title{Beyond Graph Vocabulary: Embedded Token Flow for Graph Foundation Models}
\author{
    Haonan Yuan\textsuperscript{\rm 1}\thanks{This work was completed at Beihang University. The author is currently a postdoctoral researcher at Tsinghua University.}, Qingyun Sun\textsuperscript{\rm 1}, Jingsheng Zhang\textsuperscript{\rm 1}, Xingcheng Fu\textsuperscript{\rm 2}, Tianyu Chen\textsuperscript{\rm 1},\\Peng Cui\textsuperscript{\rm 3}, Jianxin Li\textsuperscript{\rm 1}\thanks{Corresponding author.}
}
\affiliations{
    \textsuperscript{\rm 1}School of Computer Science and Engineering, Beihang University, Beijing, China\\
    \textsuperscript{\rm 2}Key Lab of Education Blockchain and Intelligent Technology, Guangxi Normal University, Guilin, China\\
    \textsuperscript{\rm 3}Department of Computer Science and Technology, Tsinghua University, Beijing, China\\
    \{yuanhn, sunqy, zhangjingsheng, tianyuc, lijx\}@buaa.edu.cn, fuxc@gxnu.edu.cn, cuip@tsinghua.edu.cn
}

\begin{document}

\maketitle

\begin{abstract}
Graph Foundation Models seek to transfer knowledge across diverse graph domains and tasks, yet their generalization and scaling abilities remain largely limited by the absence of a unified and extensible token interface.
Although the great success of Large Language Models suggests tokenization as a simple but powerful scaling principle, graph tokens differ fundamentally from language tokens: they lack explicit supervision, emerge at multiple structural scales, and vary with target contexts, which makes the finite and discrete graph vocabulary set insufficient for modeling the open and continuous space of transferable graph semantics.
To address these challenges, we propose \textbf{\modelname}, a token-flow framework that conditionally generates context-aware graph tokens in a continuous embedding space for few-shot GFM adaptation.
To learn a transferable token interface without explicit token-level supervision, we propose a self-supervised pre-training mechanism to construct a multi-scale token memory.
To extrapolate from the finite graph vocabulary set to an open token space, we establish the conditional continuous flow over token embeddings for contextual token generation.
To selectively inject generated tokens without introducing negative transfer, we introduce sparse-attentive token prompting for contextual fine-tuning.
Extensive experiments on extreme few-shot node and graph classification tasks demonstrate that \modelname~outperforms 16 state-of-the-art baselines on seven benchmarks in terms of effectiveness, robustness, and efficiency.
\end{abstract}

\section{Introduction}
\label{sec:intro}

Graph Foundation Models (GFMs) aim to learn transferable domain knowledge from large-scale heterogeneous graphs, enabling a unified model to generalize across graph domains, datasets, and downstream tasks~\cite{sun2026structured}.
Their broader target is to establish a scalable graph learning paradigm that acquires transferable domain knowledge from the heterogeneous graphs and adapts it to the unseen environments.
Recent advances in GFMs have improved cross-domain transfer and downstream adaptation through self-supervised pre-training and graph prompting~\cite{liu2023graphprompt}.
Nevertheless, their generalization and scaling capabilities remain limited, particularly under the extreme few-shot adaptation to unseen domains~\cite{yuan2025bridge,yuan2025graver}.
A central bottleneck is the lack of a unified and extensible token interface that explicitly organizes domain knowledge and decouples it from individual pre-training graphs.
Consequently, domain knowledge is often implicitly encoded in model parameters or coupled with pre-training distributions, limiting its transfer to unseen domains and downstream tasks~\cite{yuan2025graver}.

\begin{figure}[!t]
    \centering
    \includegraphics[width=1\linewidth]{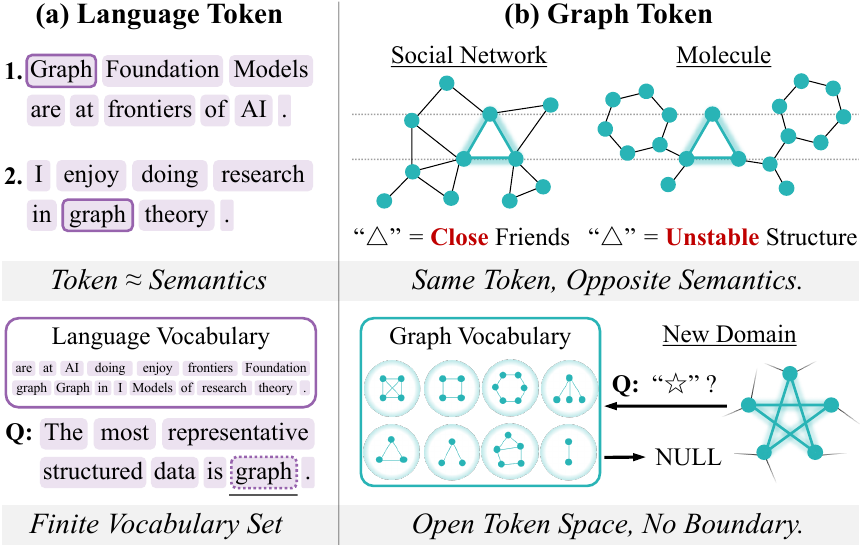}
    \caption{From discrete vocabulary to continuous token flow.}
    \label{fig:motivation}
    \vspace{-0.2cm}
\end{figure}

The success of Large Language Models (LLMs) highlights tokenization as a fundamental scaling principle~\cite{sennrich2016subword}.
As in Figure~\ref{fig:motivation}(a), language is denoted as sequences of discrete tokens drawn from a shared vocabulary, which enables large-scale next-token prediction and unified modeling over the diverse contexts and tasks~\cite{brown2020language}.
Inspired by this, recent studies introduced graph prompts, motifs, and subgraphs as reusable token units for GFM pre-training and adaptation~\cite{liu2023graphprompt,yuan2025graver}.
These approaches expose domain knowledge through explicit graph units and use them for augmentation, prompting, or downstream transfer~\cite{yuan2025graver}.
Their progress demonstrates the potential of graph tokens as an interface between pre-trained knowledge and downstream reasoning.

However, the assumptions underlying language tokenization do not readily extend to graphs.
Language tokens have stable symbolic identities, explicit order, and abundant token-level supervision.
Graph tokens instead emerge from the coupling of topology, feature semantics, and context.
They lack explicit supervision, span multiple structural scales, and vary in meaning across domains and tasks.
For example, a triangle may denote a close friendship group in a social network, yet represent a strained three-membered ring when coupled with atom and bond features in a molecular graph.

These differences expose three intrinsic limitations of the graph-vocabulary paradigm.
First, the graph semantic space is combinatorial and open-ended, whereas any graph vocabulary set provides only finite coverage.
Second, fixed token identities cannot fully capture context-dependent semantics and relevance.
Third, retrieval from a predefined vocabulary remains bounded by observed token support, while adaptation to unseen domains often requires extrapolation beyond pre-training distributions.
As illustrated in Figure~\ref{fig:motivation}(b), existing token-based GFMs are therefore constrained by finite token inventories, calling for an open representation space that accommodates context-dependent semantics.

This motivates a paradigm shift from \textit{graph vocabulary} to \textit{graph token flow}.
Observed graph tokens are viewed as finite support points in a continuous graph semantic space, and graph token is formulated as target-conditioned transport over token embeddings.
This formulation enables extrapolation beyond observed vocabularies and target-aware adaptation, with tokenization anchoring domain knowledge, continuous flow extending finite token support, and contextual interaction aligning generated tokens with the target graph.

In this paper, we propose \textbf{\modelname}, a token-flow framework for few-shot GFM adaptation.
To learn a transferable token interface without explicit supervision, \modelname~constructs a multi-scale token memory via self-supervised pre-training.
To extend beyond finite graph vocabularies, it learns a target-conditioned continuous flow over token embeddings and generates task-relevant graph tokens in an open semantic space.
To selectively incorporate the generated domain knowledge, \modelname~further introduces sparse-attentive token prompting, which associates each target instance with a small subset of the relevant tokens without altering the original graph topology.
Together, these components recast graph tokens as the adaptive semantic states and provide an extensible token interface for cross-domain GFM adaptation.
Our contributions are summarized as follows:
\begin{itemize}[leftmargin=*]
    \item We establish graph token flow as a tokenization paradigm for GFMs. It treats graph tokens as finite support points in an open semantic space and enables target-conditioned token generation beyond predefined graph vocabularies.
    \item We propose \textbf{\modelname}, which integrates the multi-scale token memory, conditional token flow, and sparse-attentive prompting for self-supervised token discovery, semantic extrapolation, and target-aware adaptation.
    \item Extensive experiments on the extreme few-shot node and graph classification tasks demonstrate that \modelname~outperforms 16 state-of-the-art baselines in terms of effectiveness, robustness, and efficiency.
\end{itemize}

\section{Related Work}
\label{sec:related_work}
We briefly review the literature related to the works.
A more comprehensive discussion is provided in Appendix~\ref{sec:related_work_app}.

\subsection{Graph Foundation Models}
\label{sec:related_work_gfm}
Existing GFMs broadly follow GNN-based, LLM-based, and hybrid paradigms.
GNN-based methods pursue transferability via structural augmentation~\cite{shi2026sa2gfm}, synthetic pre-training~\cite{zhang2026priordata}, and domain-incremental learning~\cite{guo2025graphkeeper}.
Dynamic GFMs use domain-conditioned prompts~\cite{yuan2026dygfm,yuan2026urbandygfm} under distribution shifts~\cite{sun2026evolving}.
Hybrid methods align graph representations with LLM token spaces~\cite{chen2024llaga}.
Retrieval supplies graph context for adaptation and reasoning~\cite{yuan2026raggfm,yuan2026retrieving,jiang2024ragraph}.
Membership inference~\cite{luo2026privacy} and backdoor attacks~\cite{luo2026backdoor} expose risks of sharing pretrained models.

\subsection{Graph Tokenization and Discretization}
\label{sec:related_work_token}
Graph tokenization evolved from predefined structural units to learnable tokenizers and discrete codebooks.
Structure-based methods represent nodes or edges as tokens~\cite{kim2022pure}.
Related methods pool graphs~\cite{luo2024reipool}, mine critical subgraphs~\cite{li2023adaptive}, or model their geometry~\cite{guo2025graphmore,li2026riemannian,fu2026curvature}.
Learnable methods discover multi-scale units from data~\cite{chen2025hierarchical}.
Quantization maps continuous graph embeddings to reusable codes~\cite{wang2025learning,bo2025quantizing,xia2023mole}.
These token spaces remain finite and often domain-specific.

\subsection{Graph Diffusion and Flow Models}
\label{sec:related_work_flow}
Graph autoencoders reconstruct graphs for anomaly detection~\cite{zhang2026dual}.
In brain graph learning~\cite{luo2024braingraph}, self-expression generates a consensus graph across modalities~\cite{luo2026selfexpression}.
Graph generators use discrete diffusion~\cite{vignac2022digress}, geometric latent diffusion~\cite{fu2024hyperbolic,xu2023geometric}, invertible flows~\cite{luo2021graphdf,shigraphaf}, or flow matching~\cite{qin2025defog,eijkelboom2024variational}.
Although effective for graph generation, these methods primarily model complete graphs or discrete graph states, leaving target-conditioned generation of continuous graph token representations underexplored.

\section{Preliminary}
\label{sec:preliminary}
\textbf{Notations.}
Let $G_i=(\mathcal{V}_i,\mathcal{E}_i)$ denote a graph with adjacency matrix $\mathbf{A}_i\in\{0,1\}^{N_i\times N_i}$ and node features $\mathbf{X}_i\in\mathbb{R}^{N_i\times d_i}$, where $N_i=|\mathcal{V}_i|$ and $d_i$ is the feature dimension. Its hidden representations are denoted by $\mathbf{H}_i\in\mathbb{R}^{N_i\times d_h}$.

\textbf{Pre-training and Few-shot Adaptation.}
$\mathcal{G}^{\mathcal{S}}=\{G_i^{\mathcal{S}}\}_{i=1}^{n}$ denote labeled source graphs from domains $\mathcal{D}^{\mathcal{S}}=\{D_i^{\mathcal{S}}\}_{i=1}^{n}$, with their labels $\mathcal{Y}^{\mathcal{S}}=\{Y_i^{\mathcal{S}}\}_{i=1}^{n}$.
A GFM is denoted by $f_{\boldsymbol{\theta}}$ and pre-trained on the multi-domain source graphs, yielding frozen parameters $\boldsymbol{\theta}^{\star}$. For node $v$, its embedding is given by $\mathbf{h}_v=f_{\boldsymbol{\theta}}(G,v)$.
For a seen or unseen target domain $D^{\mathcal{T}}$, an $m$-shot support set $\mathcal{S}^{\mathcal{T}}$ and an unlabeled query set $\mathcal{Q}^{\mathcal{T}}$ are constructed. Graph prompts are optimized on $\mathcal{S}^{\mathcal{T}}$ with the backbone fixed and then used to predict labels for $\mathcal{Q}^{\mathcal{T}}$.

\begin{figure*}[!t]
    \centering
        \begin{minipage}{\textwidth}
            \hspace{-0.11cm}
            \begin{adjustbox}{width=1.01\linewidth}
            \input{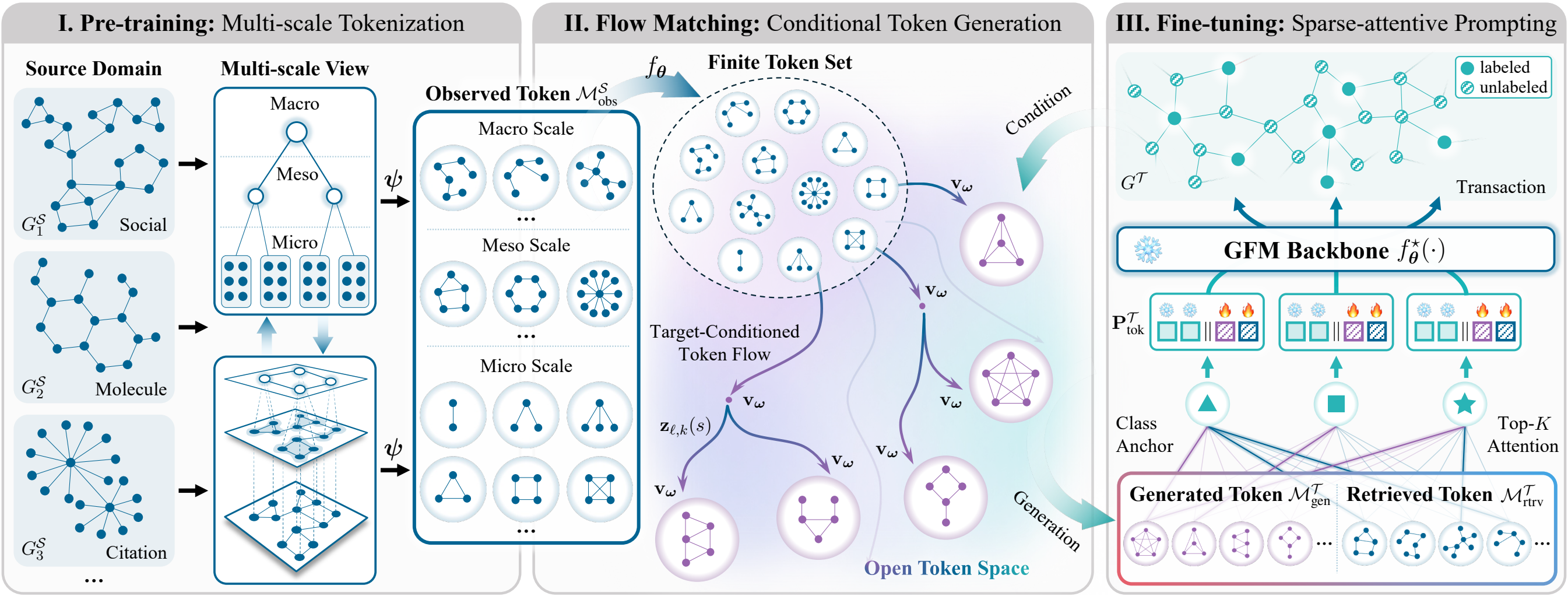}
            \end{adjustbox}
        \end{minipage}
    \vspace{-0.3cm}
    \caption{Overview of \modelname. \textbf{(I)} Self-supervised graph tokenization constructs multi-scale token memory. \textbf{(II)} Continuous embedding flow generates target-conditioned tokens beyond observed support. \textbf{(III)} Sparse-attentive token prompting enables contextual fine-tuning of a frozen GFM.}
\label{fig:framework}
\end{figure*}

\section{Method: \modelname}
\label{sec:method}
In this section, we elaborate on the proposed \modelname~with its framework illustrated in Figure~\ref{fig:framework}, which establishes on one principle: \textit{graph tokens are contexts, not answers.}

\subsection{Self-supervised Graph Tokenization for Multi-scale Token Memory}
\label{sec:tokenization}
Tokenization determines which graph structures a model sees~\cite{bechler2026lost}. The fixed-radius neighbors couple token semantics with graph-specific density and scale, whereas flat communities obscure fine-grained roles. We therefore infer token boundaries and scales using a unified information-theoretic criterion, producing comparable multi-scale contexts across multi-domain graphs.

\textbf{Multi-scale Token Discovery.}
To discover graph tokens without prescribing their granularity, we first map features $\mathbf{X}_i^{\mathcal{S}}$ into a shared semantic space $\widetilde{\mathbf{X}}_i^{\mathcal{S}}\in\mathbb{R}^{N_i\times d}$ by truncated SVD~\cite{stewart1993early} and text encoders~\cite{yuan2025graver}.
We then infer token boundaries and scales from topology, yielding intrinsic multi-scale contexts across domains.
For each $G_i^{\mathcal{S}}$, let $\mathcal{T}_i$ be a coding tree whose node $\alpha$ represents $S_\alpha\subseteq\mathcal{V}_i$~\cite{li2016structural}. Its structural entropy is:
\begin{equation} H_{\text{SE}}\left(G_i^{\mathcal{S}},\mathcal{T}_i\right)=\sum_{\alpha\neq\lambda}\frac{g_\alpha}{\operatorname{vol}(\mathcal{V}_i)}\log\frac{\operatorname{vol}\left(S_{\operatorname{pa}(\alpha)}\right)}{\operatorname{vol}\left(S_\alpha\right)},
\label{eq:structural_entropy}
\end{equation}
where $\lambda$, $\operatorname{pa}(\alpha)$, $g_\alpha$, $\operatorname{vol}(S)$ denote the root, parent, boundary size, and graph volume, respectively.
$H_{\text{SE}}$ quantifies the description complexity of graph transitions under a hierarchical partition.
We seek the bounded-height coding tree:
\begin{equation} \mathcal{T}_i^\star=\arg\min_{\mathcal{T}\in\Pi_L\left(G_i^{\mathcal{S}}\right)}H_{\text{SE}}\left(G_i^{\mathcal{S}},\mathcal{T}\right),
\label{eq:optimal_coding_tree}
\end{equation}
where $\Pi_L(G_i^{\mathcal{S}})$ contains trees of the height at most $L$. The resulting hierarchy identifies compact graph units with clear boundaries, while depth provides an intrinsic structural scale.

\textbf{Entropy Approximation.} To make Eq.~\eqref{eq:optimal_coding_tree} tractable, we replace the combinatorial search over coding trees with candidate selection at each parent context. For a parent unit $P$, we construct a multi-scale candidate family $\mathcal{C}_P=\bigcup_{\ell=1}^{L}\mathcal{C}_{P,\ell}$ through community partitioning, recursive refinement, and ego neighbors. For each candidate $S \subset P$, let $m_S$ and $g_S$ denote its internal-edge count and boundary size, respectively. Since $\operatorname{vol}(S)\!=\!2m_S\!+\!g_S$, we define the surrogate score $q_{\text{SE}}$: \begin{equation} b(S)=\frac{g_S}{m_S+g_S}, \quad q_{\text{SE}}(S)=b(S)+\eta\cdot\operatorname{depth}(S), \label{eq:entropy_surrogate} \end{equation} where $b(S)$ measures boundary exposure and $\operatorname{depth}(S)$ discourages excessive hierarchical fragmentation. $\eta$ is the trade-off hyper-parameter. We select $\widehat{S}=\arg\min_{S\in\mathcal{C}_P}q_{\text{SE}}(S)$. Then, the local structural-entropy contribution of $S$ is:
\begin{equation}
h_{\text{SE}}(S | P)
=
\frac{g_S}{\operatorname{vol}(\mathcal{V}_i)}
\log\frac{\operatorname{vol}(P)}{\operatorname{vol}(S)}
=
A(S | P)\frac{g_S}{\operatorname{vol}(S)},
\label{eq:local_entropy}
\end{equation}
where $A(S | P)=\frac{\operatorname{vol}(S)}{\operatorname{vol}(\mathcal{V}_i)}
\log\frac{\operatorname{vol}(P)}{\operatorname{vol}(S)}$ is a relative-scale factor.

\begin{prop}[\textbf{Constant-factor Entropy Surrogate}]
\label{prop:entropy_surrogate}
Suppose $m_S\!+\!g_S\!>\!0$ and $0\!<a_-\!\leqslant A(S | P)\!\leqslant\! a_+$ for all $S\in\mathcal{C}_P$:
\begin{equation}
\frac{a_-}{2}b(S)
\leqslant
h_{\text{SE}}(S | P)
\leqslant
a_+b(S).
\label{eq:entropy_surrogate_bound}
\end{equation}
\end{prop}

\noindent Proposition~\ref{prop:entropy_surrogate} establishes boundary exposure ratio $b(S)$ as a constant-factor surrogate for the local structural entropy $h_{\text{SE}}$.

Let $S_{\mathcal{C}}^\star\!=\!\arg\min_{S\in\mathcal{C}_P}h_{\text{SE}}(S | P)$ represent the exact entropy minimizer. Denote $\mathcal{F}_P$ as the full feasible family, and $S^\star\!=\!\arg \min_{S\in\mathcal{F}_P}h_{\text{SE}}(S | P)$ its unrestricted minimizer.
\begin{prop}[\textbf{Approximation Error Upper Bound}]
\label{prop:approximation_error}
Suppose $\operatorname{depth}(S)\leqslant L$ for all $S\in\mathcal{C}_P$.
The total approximation error
$\epsilon=h_{\text{SE}}(\widehat{S} | P)-h_{\text{SE}}(S^\star | P)$ is upper bounded by:
\begin{equation}
\epsilon
\leqslant
(\kappa-1)h_{\text{SE}}(S^\star | P)
+\kappa\epsilon_\text{cov}
+a_+\cdot\eta L,
\quad
\kappa=\frac{2a_+}{a_-},
\label{eq:approximation_bound}
\end{equation}
\end{prop}

\noindent
where $\widehat{S}\!=\!\arg\min_{S\in\mathcal{C}_P}q_{\text{SE}}(S)$ is the candidate selected by the surrogate objective,
$\epsilon_\text{cov}\!=\!h_{\text{SE}}(S_{\mathcal{C}}^\star | P)\!-\!h_{\text{SE}}(S^\star | P)$ denotes the candidate-coverage error,
$\kappa$ quantifies the distance between $b(S)$ and $h_{\text{SE}}(S | P)$, where a smaller $\kappa$ indicates a tighter error approximation, and vice versa.

Proposition~\ref{prop:approximation_error} decomposes the approximation error into the surrogate distortion, finite candidate coverage, and depth regularization.
Detailed proofs of Proposition~\ref{prop:entropy_surrogate} and Proposition~\ref{prop:approximation_error} are provided in Appendix~\ref{sec:surrogate_proof} and Appendix~\ref{sec:error_proof}.

\textbf{Context Space Learning.}
The entropy-guided hierarchy provides discrete graph structural units with intrinsic boundaries and scales.
To align graph units discovered from different source domains and support consistent token generation, we embed them into a shared context space while retaining contextual identities.
For a token $\tau$ induced by $S_\tau$, we define:
\begin{equation}
\tau=
\left(
G_i^{\mathcal{S}}[S_\tau],
\widetilde{\mathbf{X}}_i^{\mathcal{S}}[S_\tau],
\mathbf{r}_\tau
\right),
\quad
\mathbf{h}_\tau=\boldsymbol{\psi}(\tau)\in\mathbb{R}^{d_{\tau}},
\label{eq:token_embedding}
\end{equation}
where $\boldsymbol{\psi}$ is the learnable token encoder, token embedding $\mathbf{h}_\tau$ captures the coupled topology and feature semantics.
Each $\tau$ is further associated with a structural attribute vector $\mathbf{r}_\tau$:
\begin{equation}
\mathbf{r}_\tau=
\left[
|S_\tau|,
|\mathcal{E}_i[S_\tau]|,
\rho_\tau,
b(S_\tau),
q_{\text{SE}}(S_\tau)
\right]^\top,
\label{eq:token_attributes}
\end{equation}
which tracks node count, internal-edge count, subgraph density, boundary ratio, and structural-entropy surrogate score, respectively, serving as the reconstruction target of $\mathcal{L}_{\text{rec}}$.
We also define the discrete structural coordinate as:
\begin{equation}
\mathbf{c}_\tau^{\text{str}}
=
\left(
c_\tau^{\text{domain}},
c_\tau^{\text{scale}},
c_\tau^{\text{proto}}
\right),
\label{eq:structural_coordinate}
\end{equation}
which records source domain, hierarchy-derived scale, and unsupervised prototype.
Notably, $c_\tau^{\text{scale}}$ is determined by the coding-tree depth, while depth is not included in $\mathbf{r}_\tau$.

\textbf{Token Encoder Optimization.}
The $\mathbf{h}_\tau$ encodes continuous token semantics, $\mathbf{r}_\tau$ summarizes observable structural statistics, and $\mathbf{c}_\tau^{\text{str}}$ provides discrete coordinates for organizing the context space.
Token encoder $\boldsymbol{\psi}(\cdot)$ is optimized by:
\begin{equation}
\mathcal{L}_{\text{tok}}
=
\mathcal{L}_{\text{rec}}
+
\lambda_1\mathcal{L}_{\text{con}},
\label{eq:token_objective}
\end{equation}
where $\lambda_1$ is the hyper-parameter.
$\mathcal{L}_{\text{rec}}$ preserves observable structural attributes by reconstructing $\mathbf{r}_\tau$ from $\mathbf{h}_\tau$ with mean squared error (MSE). In contrast, $\mathcal{L}_{\text{con}}$ organizes token space by promoting similarity among tokens related by prototype, scale, hierarchy, and contrasting them with cross-domain tokens.
Detailed implementations are in Appendix~\ref{sec:token_objectives}.

\textbf{Multi-domain Joint Pre-training.}
To learn transferable knowledge across multiple source domains, we jointly pre-train the GFM backbone encoder using a universal task template based on the ego-graph similarity~\cite{liu2023graphprompt}.
For each anchor node $v$, a neighbor node $v^+$ forms the positive pair, while $\{v_j^-\}$ are sampled as negatives.
The objective is:
\begin{equation}
\!\!\!\!\!
\mathcal{L}_{\text{pre}}
\!\!=\!\!
-\frac{1}{|\mathcal{V}^{\mathcal{S}}|}
\!\!\sum_{v\in\mathcal{V}^{\mathcal{S}}}\!\!
\log\!
\scalebox{0.8}{$
\displaystyle
\frac{
\exp\!\big(\big\langle\mathbf{h}_v,\mathbf{h}_{v^+}\big\rangle/t\big)
}{
\exp\!\big(\!\big\langle\mathbf{h}_v,\mathbf{h}_{v^+}\!\big\rangle/t\big)
\!\!+\!\!
\sum_{j=1}^{K_{\text{neg}}}
\exp\!\big(\!\big\langle\mathbf{h}_v,\mathbf{h}_{v_j^-}\!\big\rangle/t\big)
}\!,\!\!\!\!
$}
\label{eq:gfm_pretraining}
\end{equation}
where $\langle\cdot,\cdot\rangle$ denotes cosine similarity, and $t$ is the temperature.
After pre-training, the GFM parameters $\boldsymbol{\theta}^{\star}$ are frozen.

\textbf{Open Token Memory.}
Learned tokens are organized into:
\begin{equation}
\mathcal{M}_{\text{obs}}^{\mathcal{S}}
=
\bigcup_{\ell\in\mathcal{K}}
\left\{
\left(
\mathbf{h}_\tau,
\mathbf{c}_\tau^{\text{str}},
\mathbf{r}_\tau
\right)
\;\middle|\;
c_\tau^{\text{scale}}=\ell
\right\},
\label{eq:observed_token_memory}
\end{equation}
where $\mathcal{K}$ indexes the discovered structural scales.
The memory $\mathcal{M}_{\text{obs}}^{\mathcal{S}}$ provides finite observations of an open token space and serves as empirical support for conditional flow learning.

\subsection{Continuous Embedding Flow for Conditional Token Generation}
\label{sec:flow}
Existing GFMs learn shared knowledge, while extrapolation beyond observed contexts remains underexplored.
While the observed $\mathcal{M}_{\text{obs}}^{\mathcal{S}}$ keeps only finite support for an open graph token space, we formulate token generation as target-conditioned transport through flow matching in embedding space~\cite{lipman2023flow,hu2026elf},
enabling learned domain knowledge to extend beyond observed support without token discretization or graph reconstruction.

\textbf{Conditional Token Flow.}
To preserve domain, scale, and prototype identities during continuous transport, we route a shared velocity field by structural coordinate $\mathbf{c}_\tau^{\text{str}}$.
For $\tau$ extracted from $G_i^{\mathcal{S}}$, we construct its context and flow condition:
\begin{equation}
\mathbf{u}_i^{\mathcal{S}}
=
\operatorname{Proj}_{d_\text{ctx}}
\left(
\operatorname{Pool}
\left(
\mathbf{H}_i^{\mathcal{S}}
\right)
\right),
\quad
\boldsymbol{\xi}_\tau
=
\boldsymbol{\gamma}
\left(
\mathbf{c}_\tau^{\text{str}}
\mathbin{\Vert}
\mathbf{u}_i^{\mathcal{S}}
\right),
\label{eq:flow_condition}
\end{equation}
where $\mathbf{u}_i^{\mathcal{S}}$ summarizes the source graph, and $\boldsymbol{\gamma}$ encodes the structural coordinate and graph context into a unified condition.
The attribute $\mathbf{r}_\tau$ is used only for context-space learning and does not participate in the flow generation.
Given an observed token embedding $\mathbf{h}_\tau$, we sample
$\boldsymbol{\epsilon}\sim\mathcal{N}(\mathbf{0},\mathbf{I}_{d_\tau})$
and $s\sim\mathcal{U}(0,1)$, and define the linear probability path:
\begin{equation}
\mathbf{z}_s
=
(1-s)\boldsymbol{\epsilon}
+
s\mathbf{h}_\tau,
\quad\text{velocity:}~
\frac{\partial\mathbf{z}_s}{\partial s}
=
\mathbf{h}_\tau-\boldsymbol{\epsilon},
\label{eq:token_flow_path}
\end{equation}
where $\mathbf{z}_s$ is the intermediate token state at continuous time $s$, interpolating from the Gaussian prior $\mathbf{z}_0=\boldsymbol{\epsilon}$ to the observed token embedding $\mathbf{z}_1=\mathbf{h}_\tau$.
Velocity field is optimized by:
\begin{equation}
\mathcal{L}_{\text{flow}}
=
\mathbb{E}_{\tau,s,\boldsymbol{\epsilon}}
\left[
\frac{1}{d_\tau}
\big\|
\mathbf{v}_{\boldsymbol{\omega}}
\left(
\mathbf{z}_s,
s,
\boldsymbol{\xi}_\tau
\right)
-
\left(
\mathbf{h}_\tau-\boldsymbol{\epsilon}
\right)
\big\|_2^2
\right],
\label{eq:flow_matching_objective}
\end{equation}
where $\mathbf{v}_{\boldsymbol{\omega}}$ denotes the learnable velocity field.
Flow matching learns continuous transport from simple prior to token space, enabling new trajectories to reach embeddings beyond the finite observed memory.
Conditioning velocity field on structural coordinates and graph context guides these trajectories toward domain-, scale-, and prototype-specific regions, thereby enabling conditional token generation.

\textbf{Target-conditioned Online Generation.}
To specialize the learned flow to the target domain, we condition the token generation on the target graph and its few-shot support set (fine-tuning samples).
Their joint context is constructed as:
\begin{equation}
\mathbf{u}^{\mathcal{T}}
\!\!=\!
\operatorname{Proj}_{d_\text{ctx}}\!
\left(
\operatorname{Pool}
\left(
\mathbf{H}^{\mathcal{T}}
\right)
\right)
\!+\!
\operatorname{Proj}_{d_\text{ctx}}
\!\Big(
\frac{1}{|\mathcal{S}^{\mathcal{T}}|}
\!\sum_{u\in\mathcal{S}^{\mathcal{T}}}
\!\!\mathbf{h}_u^{\mathcal{T}}
\Big),
\label{eq:target_flow_context}
\end{equation}
where $\mathbf{h}_u^{\mathcal{T}}$ denotes the latent embedding of support instance $u$ (node or graph), which identifies its task-relevant region.
For each scale $\ell\in\mathcal{K}$, target-conditioned retrieval selects $K_\ell$ structural coordinates
$\{\mathbf{c}_{\ell,k}^{\text{str}}\}_{k=1}^{K_\ell}$
from $\mathcal{M}_{\text{obs}}^{\mathcal{S}}$, where
$c_{\ell,k}^{\text{scale}}=\ell$.
Each selected coordinate defines the target flow condition:
\begin{equation}
\boldsymbol{\xi}_{\ell,k}^{\mathcal{T}}
=
\boldsymbol{\gamma}
\left(
\mathbf{c}_{\ell,k}^{\text{str}}
\mathbin{\Vert}
\mathbf{u}^{\mathcal{T}}
\right).
\label{eq:target_flow_condition}
\end{equation}
The retrieved coordinates provide domain-, scale-, prototype-specific routing anchors, while $\mathbf{u}^{\mathcal{T}}$ adapts their realization to the target domain.
Starting from initial token state $\mathbf{z}_{\ell,k}(0)=\boldsymbol{\epsilon}_{\ell,k}\sim\mathcal{N}(\mathbf{0},\mathbf{I}_{d_\tau})$, we solve:
\begin{equation}
\frac{\mathrm{d}\mathbf{z}_{\ell,k}(s)}{\mathrm{d}s}
=
\mathbf{v}_{\boldsymbol{\omega}}
\left(
\mathbf{z}_{\ell,k}(s),
s,
\boldsymbol{\xi}_{\ell,k}^{\mathcal{T}}
\right),
\quad
\widehat{\mathbf{h}}_{\ell,k}^{\mathcal{T}}
=
\mathbf{z}_{\ell,k}(1).
\label{eq:online_token_generation}
\end{equation}
The generated token memory is $
\mathcal{M}_{\text{gen}}^{\mathcal{T}}
=
\bigcup_{\ell\in\mathcal{K}}
\left\{
\widehat{\mathbf{h}}_{\ell,k}^{\mathcal{T}}
\right\}_{k=1}^{K_\ell}
$.
Conditioned at domain level, $\mathcal{M}_{\text{gen}}^{\mathcal{T}}$ serves as a shared target-adaptive context for all the few-shot queries, extrapolating the learned domain knowledge beyond finite source support.

\subsection{Sparse-attentive Token Prompting for Contextual Fine-tuning}
\label{sec:fine-tuning}
Expanding graph token space improves knowledge coverage, yet its value depends on whether task-relevant contexts can be selectively exposed to the target predictor.
We therefore combine sparse-attentive selection with learnable prompting to identify class-relevant knowledge and inject it through a parameter-efficient interface while keeping $f_{\boldsymbol{\theta}}^\star(\cdot)$ frozen.

Token memory combines retrieved and generated contexts:
\begin{equation}
\mathcal{M}^{\mathcal{T}}
\!\!=\!
\mathcal{M}_{\text{rtrv}}^{\mathcal{T}}
\cup
\mathcal{M}_{\text{gen}}^{\mathcal{T}}
\!=\!
\left\{
\mathbf{m}_j^{\mathcal{T}}
\right\}_{j=1}^{N_{\mathcal{M}}},
\quad
\mathcal{M}_{\text{rtrv}}^{\mathcal{T}}
\subseteq
\mathcal{M}_{\text{obs}}^{\mathcal{S}}.
\label{eq:target_token_memory}
\end{equation}

\textbf{Sparse-attentive Token Selection.}
To balance the broad memory coverage with the task relevance, we impose class-conditioned sparsity over token access, restricting knowledge transfer to support-aligned regions of the expanded memory.
Let $\mathcal{S}_k^{\mathcal{T}}$ denote the fine-tuning support set of class $k$, from which we construct its prototype:
$\mathbf{h}_k^{\mathcal{T}}=|\mathcal{S}_k^{\mathcal{T}}|^{-1}
\sum_{u\in\mathcal{S}_k^{\mathcal{T}}}
\mathbf{h}_u^{\mathcal{T}}$.
Each memory token is projected into the GFM representation space as
$\overline{\mathbf{m}}_j^{\mathcal{T}}
=
\mathbf{W}_{\text{mem}}\mathbf{m}_j^{\mathcal{T}}$.
Let $\overline{\mathbf{M}}^{\mathcal{T}}
=
\operatorname{Stack}
(
\{
\overline{\mathbf{m}}_j^{\mathcal{T}}
\}_{j=1}^{N_{\mathcal{M}}}
).
$
The class-specific token context is obtained by:
\begin{equation}
\mathbf{o}_k^{\mathcal{T}}
\!\!=\!
\operatorname{SparseAttn}_{K}
\left(
\mathbf{W}_{Q}\mathbf{h}_k^{\mathcal{T}},
\mathbf{W}_{K}\overline{\mathbf{M}}^{\mathcal{T}},
\mathbf{W}_{V}\overline{\mathbf{M}}^{\mathcal{T}}
\right),
\label{eq:sparse_token_attention}
\end{equation}
where $\operatorname{SparseAttn}_{K}(\cdot)$ retains the top-$K$ attention scores before softmax normalization. $\mathbf{W}_{Q}$, $\mathbf{W}_{K}$, and $\mathbf{W}_{V}$ are weight matrices.
Only $K$ tokens contribute to context, allowing the memory to extrapolate without increasing irrelevant transfer.

\textbf{Learnable Prompt Adaptation.}
To incorporate the selected knowledge through parameter-efficient adaptation, we construct a class-specific prompt bank:
\begin{equation}
\mathbf{p}_k^{\text{tok}}
\!=\!
\mathcal{P}_{\boldsymbol{\Omega}}
\left(
\mathbf{h}_k^{\mathcal{T}}
\mathbin{\Vert}
\mathbf{o}_k^{\mathcal{T}}
\right),
\quad
\mathbf{P}_{\text{tok}}^{\mathcal{T}}
\!=\!
\operatorname{Stack}
\Big(\!\!
\left\{
\mathbf{p}_k^{\text{tok}}
\right\}_{k=1}^{C^{\mathcal{T}}}
\!\Big),
\label{eq:token_prompt}
\end{equation}
where $\mathcal{P}_{\boldsymbol{\Omega}}(\cdot)$ is a lightweight prompt generator, and $\boldsymbol{\Omega}$ is a small set of trainable parameters for efficient adaptation.
The prompt bank adapts each target representation through:
\begin{equation}
\widetilde{\mathbf{h}}_u^{\mathcal{T}}
=
\mathbf{W}\!_{F}
\left(
\mathbf{h}_u^{\mathcal{T}}
\mathbin{\Vert}
\operatorname{CrossAttn}
\left(
\mathbf{h}_u^{\mathcal{T}},
\mathbf{P}_{\text{tok}}^{\mathcal{T}}
\right)
\right).
\label{eq:prompt_adaptation}
\end{equation}
This post-encoding interface incorporates token knowledge without updating $f_{\boldsymbol{\theta}}^\star$ or damaging the target context.
Motivated by graph prompt learning~\cite{liu2023graphprompt}, given $m$ labeled support samples
$\{(u_i,Y _i)\}_{i=1}^{m}$,
where $\widetilde{\mathbf{h}}_{u_i}^{\mathcal{T}}$ denotes the adapted embedding of $u_i$ (node or graph), the few-shot ($C^{\mathcal{T}}\!$-way) fine-tuning objective is formulated as:
\begin{equation}
\!\!\!
\mathcal{L}_{\text{ftn}}
\!=\!
-
\!\!\sum_{i=1}^{m}
\!\log\!
\scalebox{0.85}{$
\displaystyle
\frac{
\exp\big(
\big\langle
\widetilde{\mathbf{h}}_{u_i}^{\mathcal{T}},
\widetilde{\mathbf{h}}_{y_i}^{\mathcal{T}}
\big\rangle/
t
\big)
}{
\sum_{k=1}^{C^{\mathcal{T}}}
\!\exp\big(
\big\langle
\widetilde{\mathbf{h}}_{u_i}^{\mathcal{T}},
\widetilde{\mathbf{h}}_{k}^{\mathcal{T}}
\big\rangle/
t
\big)
}
$}
\!+\!
\scalebox{0.9}{$
\displaystyle
\lambda_2\mathcal{R}_{\text{entro}}
\!+\!
\lambda_3\mathcal{R}_{\mathbf{p}},
$}\!\!
\label{eq:prompt_objective}
\end{equation}
where $\widetilde{\mathbf{h}}_{k}^{\mathcal{T}}$ is the adapted class prototype, both $\lambda_2$ and $\lambda_3$ are hyper-parameters.
$\mathcal{R}_{\text{entro}}$ minimizes the entropy of the prediction distribution to encourage confident adaptation, while $\mathcal{R}_{\mathbf{p}}$ constrains the magnitude of the learned prompts to mitigate overfitting.
Detailed formulations are provided in Appendix~\ref{sec:prompt_objective}.
During adaptation, GFM $f_{\boldsymbol{\theta}}^\star(\cdot)$, the token encoder $\boldsymbol{\psi}(\cdot)$, and flow model remain frozen, with only $\boldsymbol{\Omega}$ optimized.

\subsection{Computational Complexity}
With the fixed dimensions and training schedules, FlowGFM scales linearly with the processed graphs, token memories, and flow evaluations. Only lightweight prompt parameter $\boldsymbol{\Omega}$ is updated online, with detailed derivations in Appendix~\ref{sec:alg}.

\section{Experiments}
\label{sec:exp}
We evaluate \modelname~in terms of predictive performance, representation quality, adaptation efficiency, and robustness.
The experiments address the following research questions:
\begin{itemize}[leftmargin=*]
    \item \textbf{RQ1:} How effective on the cross-dataset and cross-domain few-shot classification tasks? ($\rhd$~Section~\ref{sec:rq1})
    \item \textbf{RQ2:} How does each component behave?
    ($\rhd$~Section~\ref{sec:rq2})
    \item \textbf{RQ3:} What features, tokens are learned?
    ($\rhd$~Section~\ref{sec:rq3})
    \item \textbf{RQ4:} How efficient is target adaptation?
    ($\rhd$~Section~\ref{sec:rq4})
    \item \textbf{RQ5:} How sensitive to hyper-parameters?
    ($\rhd$~Section~\ref{sec:rq5})
\end{itemize}

\subsection{Experimental Settings}
\label{sec:exp_setting}

\textbf{Datasets.}
We conduct experiments on \textit{seven} graph benchmarks covering \textit{three} distinct domains.
\begin{itemize}[leftmargin=*]
    \item \textbf{Citation:}
    \texttt{Cora} \cite{sen2008collective}, \texttt{CiteSeer} \cite{li2024zerog}, \texttt{PubMed} \cite{namata2012query}, and the large-scale \texttt{ogbn-}\texttt{arXiv} \cite{hu2020open}.
    \item \textbf{Co-purchase:} \texttt{ogbn-tech} and \texttt{ogbn-home}~\cite{li2024zerog} from the large-scale co-purchase network \texttt{ogbn-products} \cite{hu2020open}.
    \item \textbf{Web Link:} \texttt{Wiki-CS}~\cite{mernyei2020wiki}, a graph derived from hyperlinks among Wikipedia articles.
\end{itemize}

\noindent \textbf{Baselines.}
We organize \textit{16} strong baselines into \textit{four} groups:
\begin{itemize}[leftmargin=*]
    \item \textbf{Vanilla GNNs:}
    \texttt{GCN} \cite{kipf2022semi} and
    \texttt{GAT} \cite{velickovic2017graph}, trained directly on target domain.

    \item \textbf{Self-supervised Graph Pre-training:}
    \texttt{DGI}~\cite{velickovic2018deep},
    \texttt{InfoGraph}~\cite{sun2020infograph},
    \texttt{DSSL}~\cite{xiao2022decoupled}, and
    \texttt{GraphACL}~\cite{xiao2024simple}.

    \item \textbf{Prompt-based Graph Adaptation:}
    \texttt{GraphPrompt} \cite{liu2023graphprompt},
    \texttt{GPF} \cite{fang2024universal},
    \texttt{UniPrompt} \cite{huang2026one},
    which utilize learnable prompts for adaptation.

    \item \textbf{Multi-domain GFMs:}
    \texttt{GFT} \cite{wang2024gft},
    \texttt{SAMGPT} \cite{yu2025samgpt},
    \texttt{GCOPE} \cite{zhao2024all},
    \texttt{MDGFM} \cite{wang2025multi},
    \texttt{RiemannGFM} \cite{sun2025riemanngfm},
    \texttt{GRAVER} \cite{yuan2025graver},
    \texttt{GAUGE} \cite{sun2026common}.
\end{itemize}

\noindent \textbf{Transfer Settings.}
We consider two transfer settings:
\begin{itemize}[leftmargin=*]
    \item \textbf{Cross-Dataset:} Pre-training and fine-tuning on \textit{different} datasets within the \textit{same} domain. Each dataset is selected as the target, the remainders collectively serving as sources.
    \item \textbf{Cross-Domain:} Transfer to datasets from an \textit{unseen} domain. Each domain is selected as the target, the others serving as sources, which is more challenging.
\end{itemize}

\noindent \textbf{Few-shot Fine-tuning Settings.}
We evaluate node and graph classification under a few-shot setting. For graph classification, ego-graphs centered on target nodes are extracted and assigned the labels of their center nodes, following the evaluation protocol used by GRAVER~\cite{yuan2025graver}. We report the mean accuracy and standard deviation over 20 repeated runs.
See Appendix~\ref{sec:exp_detail_setting} for sampling details.

\begin{table*}[!t]
\renewcommand{\arraystretch}{0.88}
  \centering
  \resizebox{\textwidth}{!}{
  \setlength{\tabcolsep}{5pt}
    \begin{tabular}{lc!{\hspace{2.5pt}}c!{\hspace{2.5pt}}c!{\hspace{2.5pt}}c!{\hspace{2.5pt}}c!{\hspace{2.5pt}}c!{\hspace{2.5pt}}c}
    \toprule
    \textbf{Setting} & \multicolumn{4}{c}{\textbf{Cross-Dataset}} & \multicolumn{3}{c}{\textbf{Cross-Domain}} \\
    \cmidrule(r{1mm}){1-1} \cmidrule(r{1mm}){2-5} \cmidrule{6-8}
    \textbf{Source} & \makecell{\citeseer~\pubmed\\ \home~\wiki} & \makecell{\cora~\pubmed\\ \home~\wiki} & \makecell{\cora~\citeseer\\ \home~\wiki} & \makecell{\cora~\citeseer~\pubmed \\ \home~\wiki} & \makecell{\cora~\citeseer\\ \pubmed~\wiki} & \makecell{\cora~\citeseer\\ \pubmed~\home} & \makecell{\home~\tech \\ \wiki} \\
    \cmidrule(r{1mm}){1-1} \cmidrule(r{1mm}){2-5} \cmidrule{6-8}
    \makecell[l]{\textbf{Target}} & \Cora & \Citeseer & \Pubmed & \Tech & \Home & \Wiki & \Arxiv \\
    \midrule[0.8pt]
    \multicolumn{8}{c}{\textbf{Node Classification}} \\
    \midrule[0.8pt]
    \texttt{GCN}~(backbone)   & 28.40\scalebox{0.75}{ ± 4.62} & 29.25\scalebox{0.75}{ ± 3.39} & 40.33\scalebox{0.75}{ ± 6.90} & 61.59\scalebox{0.75}{ ± 5.13} & 53.89\scalebox{0.75}{ ± 3.35} & 36.74\scalebox{0.75}{ ± 2.53} & 28.58\scalebox{0.75}{ ± 5.39} \\
    \texttt{GAT}   & 29.72\scalebox{0.75}{ ± 5.17} & 29.31\scalebox{0.75}{ ± 3.47} & 40.51\scalebox{0.75}{ ± 3.95} & 61.98\scalebox{0.75}{ ± 5.23} & 51.70\scalebox{0.75}{ ± 3.96} & 36.24\scalebox{0.75}{ ± 4.19} & 29.03\scalebox{0.75}{ ± 5.75} \\
    \cmidrule(r{1mm}){1-1} \cmidrule(r{1mm}){2-5} \cmidrule{6-8}
    \texttt{DGI}   & 30.77\scalebox{0.75}{ ± 3.92} & 31.41\scalebox{0.75}{ ± 4.11} & 39.97\scalebox{0.75}{ ± 5.90} & 63.76\scalebox{0.75}{ ± 3.77} & 53.31\scalebox{0.75}{ ± 2.58} & 39.20\scalebox{0.75}{ ± 5.67} & 32.15\scalebox{0.75}{ ± 4.91} \\
    \texttt{DSSL}  & 29.76\scalebox{0.75}{ ± 4.55} & 30.84\scalebox{0.75}{ ± 7.62} & 39.99\scalebox{0.75}{ ± 6.29} & 61.27\scalebox{0.75}{ ± 5.21} & 51.90\scalebox{0.75}{ ± 6.52} & 37.58\scalebox{0.75}{ ± 6.78} & 28.14\scalebox{0.75}{ ± 5.17} \\
    \texttt{GraphACL} & 35.92\scalebox{0.75}{ ± 5.61} & 33.88\scalebox{0.75}{ ± 6.69} & 42.73\scalebox{0.75}{ ± 5.26} & 66.70\scalebox{0.75}{ ± 4.29} & 58.01\scalebox{0.75}{ ± 6.32} & 40.94\scalebox{0.75}{ ± 6.65} & 35.57\scalebox{0.75}{ ± 4.29} \\
    \cmidrule(r{1mm}){1-1} \cmidrule(r{1mm}){2-5} \cmidrule{6-8}
    \texttt{GraphPrompt} & 38.02\scalebox{0.75}{ ± 6.52} & 34.57\scalebox{0.75}{ ± 6.34} & 46.19\scalebox{0.75}{ ± 7.63} & 70.11\scalebox{0.75}{ ± 6.62} & 60.99\scalebox{0.75}{ ± 7.19} & 44.02\scalebox{0.75}{ ± 6.74} & 40.74\scalebox{0.75}{ ± 6.56} \\
    \texttt{GPF}   & 40.01\scalebox{0.75}{ ± 8.21} & 40.07\scalebox{0.75}{ ± 7.64} & 47.58\scalebox{0.75}{ ± 5.83} & 70.07\scalebox{0.75}{ ± 6.55} & 59.05\scalebox{0.75}{ ± 5.85} & 44.62\scalebox{0.75}{ ± 8.68} & 40.13\scalebox{0.75}{ ± 5.07} \\
    \texttt{UniPrompt} & 42.70\scalebox{0.75}{ ± 6.36} & 39.55\scalebox{0.75}{ ± 6.69} & 45.97\scalebox{0.75}{ ± 7.98} & 72.32\scalebox{0.75}{ ± 6.71} & 62.89\scalebox{0.75}{ ± 5.56} & 43.36\scalebox{0.75}{ ± 6.29} & 39.49\scalebox{0.75}{ ± 7.13} \\
    \cmidrule(r{1mm}){1-1} \cmidrule(r{1mm}){2-5} \cmidrule{6-8}
    \texttt{GFT}   & 45.60\scalebox{0.75}{ ± 5.16} & 38.71\scalebox{0.75}{ ± 6.46} & 49.60\scalebox{0.75}{ ± 5.51} & 72.71\scalebox{0.75}{ ± 5.94} & 64.56\scalebox{0.75}{ ± 6.83} & 44.28\scalebox{0.75}{ ± 5.75} & 41.25\scalebox{0.75}{ ± 6.77} \\
    \texttt{GCOPE} & 36.27\scalebox{0.75}{ ± 3.93} & 40.42\scalebox{0.75}{ ± 4.64} & 44.75\scalebox{0.75}{ ± 4.67} & 71.26\scalebox{0.75}{ ± 5.95} & 60.39\scalebox{0.75}{ ± 6.08} & 41.80\scalebox{0.75}{ ± 4.96} & 40.00\scalebox{0.75}{ ± 6.53} \\
    \texttt{SAMGPT} & 46.79\scalebox{0.75}{ ± 6.54} & 38.65\scalebox{0.75}{ ± 6.35} & 51.92\scalebox{0.75}{ ± 9.50} & 73.62\scalebox{0.75}{ ± 7.55} & 64.32\scalebox{0.75}{ ± 7.02} & 46.03\scalebox{0.75}{ ± 6.98} & 45.27\scalebox{0.75}{ ± 5.05} \\
    \texttt{MDGFM} & 46.25\scalebox{0.75}{ ± 7.23} & 41.31\scalebox{0.75}{ ± 5.77} & 47.22\scalebox{0.75}{ ± 6.76} & 77.33\scalebox{0.75}{ ± 7.59} & 65.87\scalebox{0.75}{ ± 4.31} & 43.79\scalebox{0.75}{ ± 5.76} & 43.99\scalebox{0.75}{ ± 6.92} \\
    \texttt{RiemannGFM} & 50.98\scalebox{0.75}{ ± 6.48}    & 43.81\scalebox{0.75}{ ± 3.05}     & 55.79\scalebox{0.75}{ ± 5.86}     & 79.04\scalebox{0.75}{ ± 4.14}     & 67.56\scalebox{0.75}{ ± 3.34}     & 47.98\scalebox{0.75}{ ± 6.24}     & 47.94\scalebox{0.75}{ ± 5.95} \\
    \texttt{GRAVER} & 48.00\scalebox{0.75}{ ± 2.52} & 41.13\scalebox{0.75}{ ± 3.00} & 55.30\scalebox{0.75}{ ± 3.03} & 77.62\scalebox{0.75}{ ± 2.94} & 67.12\scalebox{0.75}{ ± 3.18} & 49.33\scalebox{0.75}{ ± 2.44} & 49.25\scalebox{0.75}{ ± 3.43} \\
    \texttt{GAUGE} & \cellcolor{gray!15}\underline{54.39\scalebox{0.75}{ ± 6.33}}    & \cellcolor{gray!15}\underline{46.13\scalebox{0.75}{ ± 7.21}}     & \cellcolor{gray!15}\underline{57.67\scalebox{0.75}{ ± 6.25}}     & \cellcolor{gray!15}\underline{83.51\scalebox{0.75}{ ± 5.24}}     & \cellcolor{gray!15}\underline{69.28\scalebox{0.75}{ ± 5.09}}     & \cellcolor{gray!15}\underline{52.20\scalebox{0.75}{ ± 4.39}}     & \cellcolor{gray!15}\underline{50.98\scalebox{0.75}{ ± 4.12}} \\
    \cmidrule(r{1mm}){1-1} \cmidrule(r{1mm}){2-5} \cmidrule{6-8}
    \textbf{FlowGFM} (ours) & \cellcolor{gray!30}\textbf{60.53}\scalebox{0.75}{ ± 7.73}    & \cellcolor{gray!30}\textbf{51.73}\scalebox{0.75}{ ± 8.05}     & \cellcolor{gray!30}\textbf{61.40}\scalebox{0.75}{ ± 4.84}     & \cellcolor{gray!30}\textbf{86.45}\scalebox{0.75}{ ± 5.34}     & \cellcolor{gray!30}\textbf{72.80}\scalebox{0.75}{ ± 3.97}     & \cellcolor{gray!30}\textbf{54.20}\scalebox{0.75}{ ± 3.17}     & \cellcolor{gray!30}\textbf{51.73}\scalebox{0.75}{ ± 4.99} \\
    \midrule[0.8pt]
    \multicolumn{8}{c}{\textbf{Graph Classification}} \\
    \midrule[0.8pt]
    \texttt{GCN}~(backbone)   & 40.07\scalebox{0.75}{ ± 4.78} & 29.53\scalebox{0.75}{ ± 5.74} & 45.25\scalebox{0.75}{ ± 7.32} & 81.16\scalebox{0.75}{ ± 4.56} & 58.82\scalebox{0.75}{ ± 2.48} & 38.46\scalebox{0.75}{ ± 4.47} & 46.05\scalebox{0.75}{ ± 4.42} \\
    \texttt{GAT}   & 36.01\scalebox{0.75}{ ± 5.09} & 25.98\scalebox{0.75}{ ± 7.84} & 41.03\scalebox{0.75}{ ± 5.77} & 77.75\scalebox{0.75}{ ± 4.92} & 59.12\scalebox{0.75}{ ± 5.97} & 38.49\scalebox{0.75}{ ± 5.11} & 40.80\scalebox{0.75}{ ± 6.87} \\
    \cmidrule(r{1mm}){1-1} \cmidrule(r{1mm}){2-5} \cmidrule{6-8}
    \texttt{InfoGraph} & 42.18\scalebox{0.75}{ ± 5.17} & 30.18\scalebox{0.75}{ ± 4.11} & 49.10\scalebox{0.75}{ ± 5.42} & 81.62\scalebox{0.75}{ ± 8.35} & 63.31\scalebox{0.75}{ ± 3.14} & 40.98\scalebox{0.75}{ ± 4.24} & 43.96\scalebox{0.75}{ ± 6.48} \\
    \texttt{DSSL}  & 41.46\scalebox{0.75}{ ± 7.91} & 32.92\scalebox{0.75}{ ± 5.24} & 47.28\scalebox{0.75}{ ± 7.71} & 83.66\scalebox{0.75}{ ± 4.99} & 60.56\scalebox{0.75}{ ± 5.39} & 41.09\scalebox{0.75}{ ± 5.18} & 47.50\scalebox{0.75}{ ± 5.20} \\
    \texttt{GraphACL} & 40.60\scalebox{0.75}{ ± 5.00} & 33.17\scalebox{0.75}{ ± 7.53} & 50.48\scalebox{0.75}{ ± 5.77} & 80.98\scalebox{0.75}{ ± 3.78} & 62.38\scalebox{0.75}{ ± 8.05} & 45.01\scalebox{0.75}{ ± 5.62} & 46.43\scalebox{0.75}{ ± 6.32} \\
    \cmidrule(r{1mm}){1-1} \cmidrule(r{1mm}){2-5} \cmidrule{6-8}
    \texttt{GraphPrompt} & 41.71\scalebox{0.75}{ ± 3.45} & 38.76\scalebox{0.75}{ ± 7.06} & 50.61\scalebox{0.75}{ ± 6.39} & 84.23\scalebox{0.75}{ ± 2.43} & 61.37\scalebox{0.75}{ ± 5.64} & 43.98\scalebox{0.75}{ ± 8.22} & 47.98\scalebox{0.75}{ ± 5.40} \\
    \texttt{GPF}   & 41.25\scalebox{0.75}{ ± 9.41} & 38.18\scalebox{0.75}{ ± 8.22} & 47.83\scalebox{0.75}{ ± 8.17} & 83.72\scalebox{0.75}{ ± 5.42} & 67.63\scalebox{0.75}{ ± 4.72} & 47.16\scalebox{0.75}{ ± 5.08} & 47.27\scalebox{0.75}{ ± 4.16} \\
    \texttt{UniPrompt} & 45.16\scalebox{0.75}{ ± 6.49} & 41.53\scalebox{0.75}{ ± 5.54} & 52.81\scalebox{0.75}{ ± 6.75} & 84.33\scalebox{0.75}{ ± 7.80} & 72.64\scalebox{0.75}{ ± 5.95} & 50.60\scalebox{0.75}{ ± 6.06} & 52.38\scalebox{0.75}{ ± 7.72} \\
    \cmidrule(r{1mm}){1-1} \cmidrule(r{1mm}){2-5} \cmidrule{6-8}
    \texttt{GFT}   & 49.40\scalebox{0.75}{ ± 5.21} & 42.75\scalebox{0.75}{ ± 4.84} & 53.20\scalebox{0.75}{ ± 4.55} & 84.44\scalebox{0.75}{ ± 5.92} & 74.72\scalebox{0.75}{ ± 4.19} & 52.91\scalebox{0.75}{ ± 5.39} & 55.64\scalebox{0.75}{ ± 6.89} \\
    \texttt{GCOPE} & 55.91\scalebox{0.75}{ ± 7.37} & 41.99\scalebox{0.75}{ ± 9.01} & 54.36\scalebox{0.75}{ ± 8.63} & 82.58\scalebox{0.75}{ ± 2.39} & 67.45\scalebox{0.75}{ ± 4.39} & 49.26\scalebox{0.75}{ ± 5.25} & 62.90\scalebox{0.75}{ ± 3.64} \\
    \texttt{SAMGPT} & 53.25\scalebox{0.75}{ ± 4.28} & 42.39\scalebox{0.75}{ ± 7.28} & 57.66\scalebox{0.75}{ ± 6.34} & 85.08\scalebox{0.75}{ ± 6.39} & 73.69\scalebox{0.75}{ ± 5.06} & 52.10\scalebox{0.75}{ ± 3.65} & 62.28\scalebox{0.75}{ ± 4.05} \\
    \texttt{MDGFM} & 56.79\scalebox{0.75}{ ± 7.63} & 43.69\scalebox{0.75}{ ± 6.40} & 57.24\scalebox{0.75}{ ± 5.69} & 86.49\scalebox{0.75}{ ± 4.15} & 74.69\scalebox{0.75}{ ± 6.97} & 55.22\scalebox{0.75}{ ± 5.04} & 62.63\scalebox{0.75}{ ± 7.70} \\
    \texttt{RiemannGFM} & \cellcolor{gray!15}\underline{60.87\scalebox{0.75}{ ± 6.54}}    & 49.96\scalebox{0.75}{ ± 5.92}     & 62.62\scalebox{0.75}{ ± 4.64}     & \cellcolor{gray!15}\underline{91.30\scalebox{0.75}{ ± 4.87}}     & 75.48\scalebox{0.75}{ ± 5.44}     & 54.75\scalebox{0.75}{ ± 4.89}     & 63.13\scalebox{0.75}{ ± 7.35} \\
    \texttt{GRAVER} & 59.20\scalebox{0.75}{ ± 2.38} & 45.50\scalebox{0.75}{ ± 2.00} & 61.70\scalebox{0.75}{ ± 2.58} & 87.33\scalebox{0.75}{ ± 1.84} & 75.46\scalebox{0.75}{ ± 2.24} & 55.90\scalebox{0.75}{ ± 2.33} & \cellcolor{gray!15}\underline{67.10\scalebox{0.75}{ ± 3.26}} \\
    \texttt{GAUGE} & 60.16\scalebox{0.75}{ ± 6.35}    & \cellcolor{gray!15}\underline{51.73\scalebox{0.75}{ ± 6.24}}     & \cellcolor{gray!15}\underline{64.29\scalebox{0.75}{ ± 6.81}}     & 89.56\scalebox{0.75}{ ± 5.29}     & \cellcolor{gray!15}\underline{76.07\scalebox{0.75}{ ± 3.78}}     & \cellcolor{gray!15}\underline{56.91\scalebox{0.75}{ ± 6.21}}     & 66.30\scalebox{0.75}{ ± 5.16} \\
    \cmidrule(r{1mm}){1-1} \cmidrule(r{1mm}){2-5} \cmidrule{6-8}
    \textbf{FlowGFM} (ours) & \cellcolor{gray!30}\textbf{64.08}\scalebox{0.75}{ ± 8.98}    & \cellcolor{gray!30}\textbf{59.17}\scalebox{0.75}{ ± 9.89}     & \cellcolor{gray!30}\textbf{71.63}\scalebox{0.75}{ ± 4.68}     & \cellcolor{gray!30}\textbf{94.85}\scalebox{0.75}{ ± 2.73}     & \cellcolor{gray!30}\textbf{79.18}\scalebox{0.75}{ ± 2.27}     & \cellcolor{gray!30}\textbf{61.18}\scalebox{0.75}{ ± 2.88}     & \cellcolor{gray!30}\textbf{68.12}\scalebox{0.75}{ ± 4.94} \\
    \bottomrule
    \end{tabular}%
    }
\vspace{-0.15cm}
  \caption{\textbf{Accuracy} (\% ± std over 20 runs) \textbf{of one-shot classification.} The best and runner-up results are highlighted in \textbf{bold} and \underline{underlined}, respectively. \raisebox{-0.035cm}{\cora} = \texttt{Cora}, \raisebox{-0.035cm}{\citeseer} = \texttt{CiteSeer}, \raisebox{-0.035cm}{\pubmed} = \texttt{PubMed}, \raisebox{-0.035cm}{\arxiv} = \texttt{ogbn-arXiv}, \raisebox{-0.035cm}{\tech} = \texttt{ogbn-tech}, \raisebox{-0.035cm}{\home} = \texttt{ogbn-home}, \raisebox{-0.035cm}{\wiki} = \texttt{Wiki-CS}. Colors indicate domains: ``\raisebox{-0.035cm}{\blue}'' = Citation, ``\raisebox{-0.035cm}{\purple}'' = Co-purchase, ``\raisebox{-0.035cm}{\red}'' = Web Link.}
\label{tab:res_node_graph_1_shot}%
\vspace{-0.2cm}
\end{table*}%

\subsection{RQ1: Few-Shot Classification}
\label{sec:rq1}

\textbf{Extreme One-shot Classification.}
Results in Table~\ref{tab:res_node_graph_1_shot} show that \modelname~ranks first in all settings, outperforming the runner-up by an average of 6.26\% and 6.87\% on node and graph tasks, respectively.
The gains are larger under cross-dataset transfer, reaching 8.35\% and 8.74\%, compared with 3.46\% and 4.37\% under cross-domain transfer, which suggests that related source domains provide closer semantic support for target-conditioned token generation. In contrast, unseen domains require farther extrapolation beyond the observed token memory.
The smaller gains on \texttt{Wiki-CS} and \texttt{ogbn-arXiv} further reflect the combined difficulty of domain shift and their 10- and 40-class one-shot label spaces.
Overall, the consistent improvements validate continuous token generation and sparse-attentive prompting under extreme label scarcity, while the stronger graph classification gains highlight the transferability of multi-scale structural contexts.

\begin{figure*}[!t]
    \begin{minipage}{0.5\textwidth}
        \includegraphics[height=2.888cm]{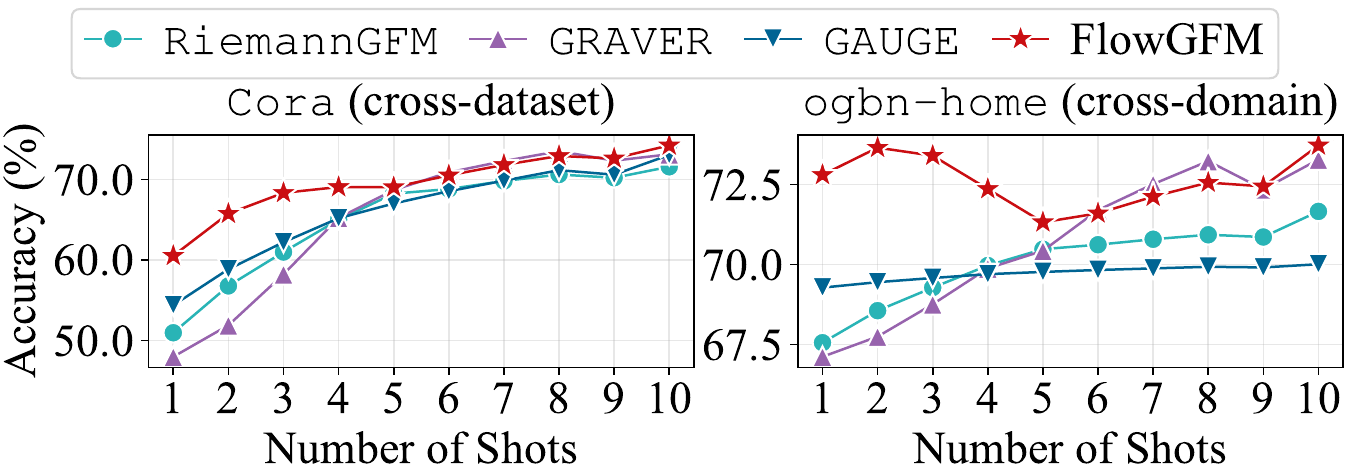}
        \vspace{-0.2cm}
        \caption{$m$-shot node classification.}
        \label{fig:m_shot_node}
    \end{minipage}
    \hspace{0.4cm}
    \begin{minipage}{0.5\textwidth}
        \includegraphics[height=2.888cm]{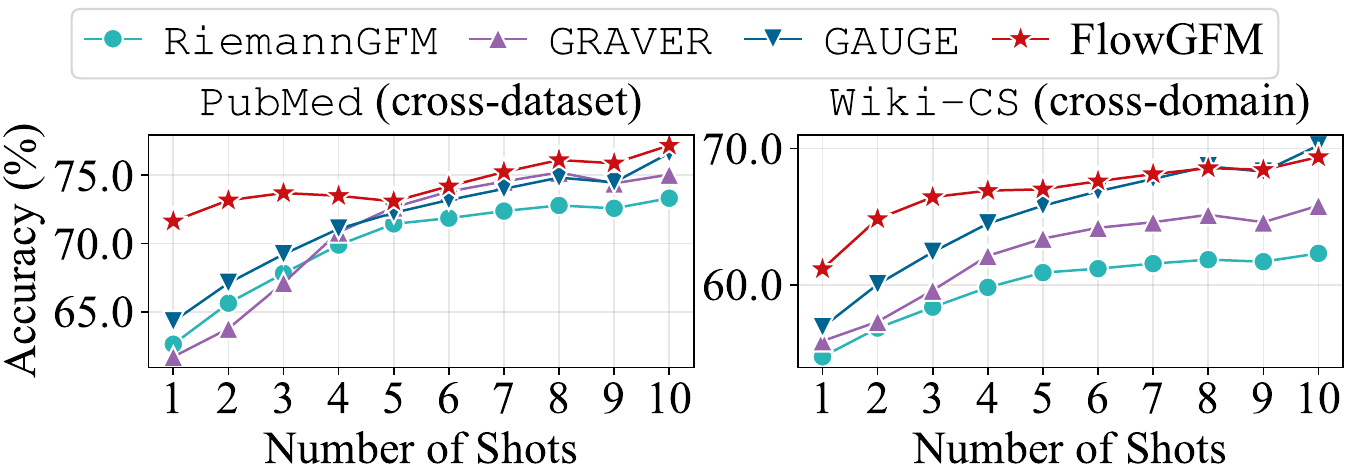}
        \vspace{-0.2cm}
        \caption{$m$-shot graph classification.}
        \label{fig:m_shot_graph}
    \end{minipage}
    \vspace{-0.38cm}
\end{figure*}

\noindent
$\boldsymbol{m}$\textbf{-shot Classification.}
Figure~\ref{fig:m_shot_node} and Figure~\ref{fig:m_shot_graph} demonstrate that \modelname~has the clearest advantage when $m\leqslant 4$ on both level classification.
As $m$ increases, richer supervision enables competing methods to learn class semantics more directly, reducing the marginal benefit of transferred token knowledge and gradually narrowing the gap.
The cross-dataset results improve relatively smoothly, whereas cross-domain behavior is more task-dependent: \texttt{GAUGE} quickly saturates on \texttt{ogbn-home} node classification but improves markedly on \texttt{Wiki-CS} graph classification, suggesting that additional labels better recalibrate local subgraph patterns than the node-level semantics under the domain shift.
Overall, \modelname~is most beneficial under extreme label scarcity and remains competitive as supervision increases.

\begin{figure}[h]
    \centering
    \includegraphics[width=1\linewidth]{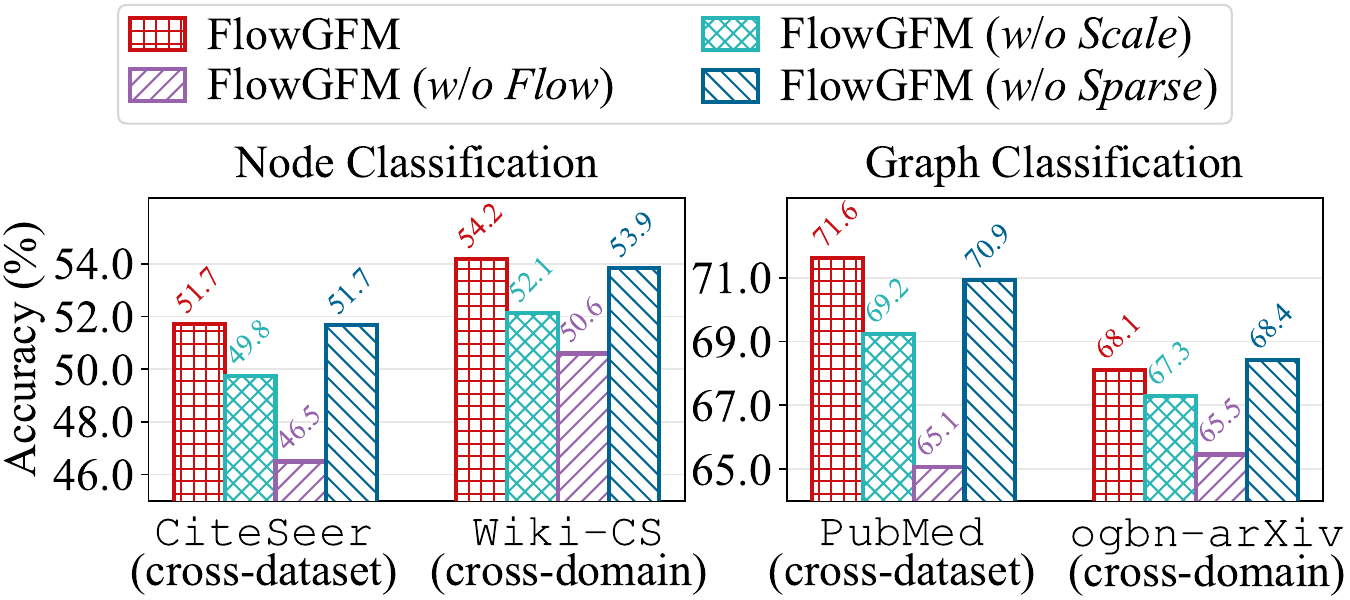}
    \vspace{-0.6cm}
    \caption{Ablation study.}
    \label{fig:ablation}
\vspace{-0.38cm}
\end{figure}

\subsection{RQ2: Ablation Study}
\label{sec:rq2}

We construct three variants of \modelname:
\begin{itemize}[leftmargin=*,itemsep=5pt minus 5pt,parsep=0pt]
    \item \textbf{\modelname~(\textit{w/o Scale}):} Replaces the multi-scale tokenization (Section~\ref{sec:tokenization}) with the fixed-scale construction.
    \item \textbf{\modelname~(\textit{w/o Flow}):} Removes the flow-based token generation (Section~\ref{sec:flow}), using only $\mathcal{M}_{\text{rtrv}}^{\mathcal{T}}$ without $\mathcal{M}_{\text{gen}}^{\mathcal{T}}$.
    \item \textbf{\modelname~(\textit{w/o Sparse}):} Replaces the sparse-attentive token prompting (Section~\ref{sec:fine-tuning}) with full attention.
\end{itemize}

\noindent Figure~\ref{fig:ablation} verifies their contributions.
Removing flow-based generation causes the largest degradation, highlighting the importance of target-conditioned token expansion.
Multi-scale tokenization further improves transferability by capturing structures at different resolutions, while sparse attention enhances performance by filtering irrelevant contexts.

\begin{figure}[b]
    \centering
    \includegraphics[width=1\linewidth]{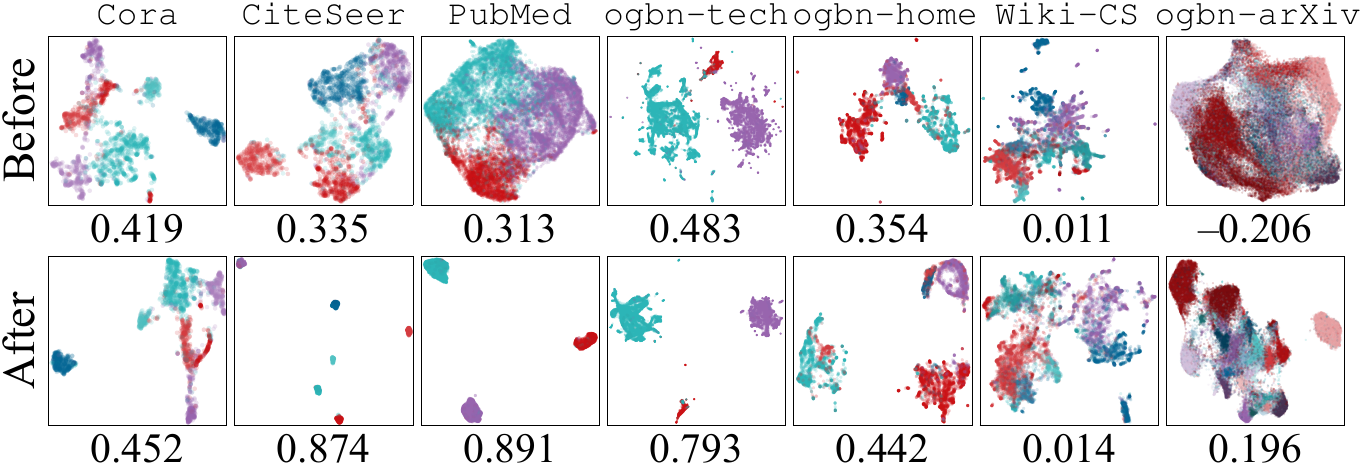}
    \vspace{-0.6cm}
    \caption{Visualizations of representations.}
    \label{fig:all_node_umap_overview}
\end{figure}
\subsection{RQ3: Representation Visualization}
\label{sec:rq3}
Figure~\ref{fig:all_node_umap_overview} visualizes node embeddings before and after token-assisted fine-tuning by UMAP~\cite{mcinnes2018umap}.
Before adaptation, class embeddings are highly entangled, particularly on the cross-domain datasets \texttt{Wiki-CS} and \texttt{ogbn-arXiv}.
After adaptation, they become more compact and separable, with improved Silhouette scores on most datasets.
For instance, the scores increase from 0.335 to 0.874 on \texttt{CiteSeer} and from 0.313 to 0.891 on \texttt{PubMed}, demonstrating that token prompts effectively align frozen GFM representations with the target task.

\begin{figure}[h]
    \centering
    \includegraphics[width=1\linewidth]{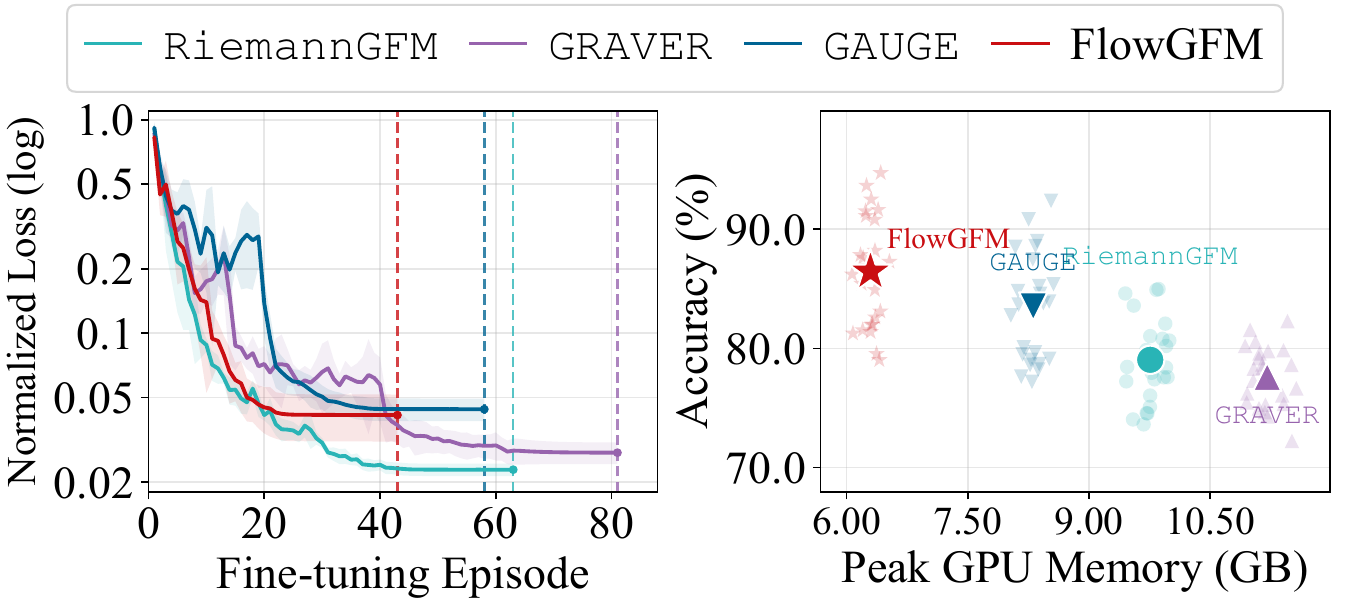}
    \vspace{-0.6cm}
    \caption{Efficiency test on \texttt{ogbn-tech} (cross-dataset).}
    \label{fig:efficiency}
    \vspace{-0.34cm}
\end{figure}

\subsection{RQ4: Efficiency Analysis}
\label{sec:rq4}
Figure~\ref{fig:efficiency} compares the fine-tuning and memory efficiency on node classification of \texttt{ogbn-tech} under the cross-dataset setting.
\modelname~converges in the fewest episodes, substantially faster than the competing baselines.
It also achieves the highest accuracy with the lowest peak memory.
Results demonstrate that sparse token prompting enables both efficient optimization and memory-efficient target adaptation.

\subsection{RQ5: Hyper-parameter Sensitivity}
\label{sec:rq5}
\begin{figure}[h]
\vspace{-0.2cm}
    \centering
    \includegraphics[width=1\linewidth]{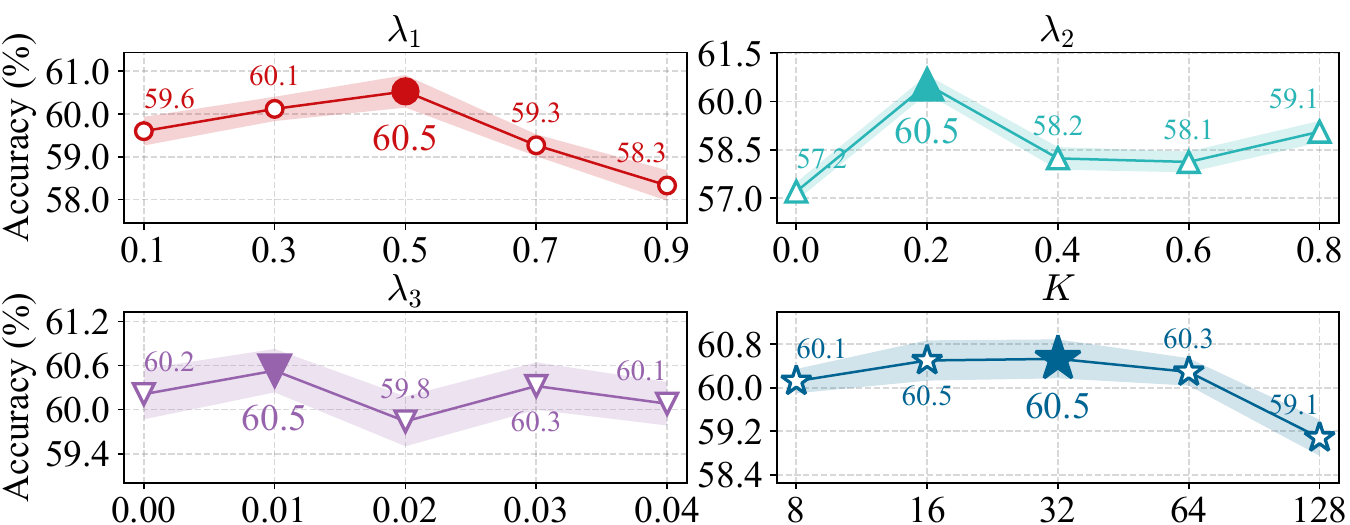}
    \vspace{-0.6cm}
    \caption{Sensitivity analysis on \texttt{Cora} (cross-dataset).}
    \label{fig:hyperparameter_sensitivity}
    \vspace{-0.34cm}
\end{figure}

We evaluate the sensitivity of \modelname~to $\lambda_1$ (Eq.~\eqref{eq:token_objective}), $\lambda_2$ (Eq.~\eqref{eq:prompt_objective}), $\lambda_3$ (Eq.~\eqref{eq:prompt_objective}), and $K$ (Eq.~\eqref{eq:sparse_token_attention}).
Figure~\ref{fig:hyperparameter_sensitivity} shows that \modelname~is generally stable across broad ranges, while overly large weights or token sets degrade accuracy.

\section{Conclusion}
\label{sec:conclusion}
We propose \modelname, a graph token-flow framework for the few-shot GFM adaptation.
By treating graph tokens as finite support points in an open semantic space, \modelname~extends static vocabularies toward continuous and target-conditioned token generation.
It further enables the transferable token discovery and selective knowledge injection by a unified token interface.
Extensive experiments on seven benchmarks demonstrate consistent improvements over 16 state-of-the-art baselines in extreme few-shot node and graph classification, as well as strong robustness and adaptation efficiency.

\section*{Acknowledgments}
The corresponding author is Jianxin Li. Authors of this work are supported by NSFC under grants No.623B2010, No.62225202, No.62672017, No.62672129, and No.62606027, by the China Postdoctoral Science Foundation under grant No.2026M801932, by the Postdoctoral Fellowship Program of CPSF under grant No.BX2026460.
{\small
\bibliography{aaai2027}}

\clearpage
\appendix
\counterwithin{table}{section}
\counterwithin{figure}{section}
\counterwithin{equation}{section}

\section{Notations}
\label{sec:notatios}

\vspace{0.2cm}
\begin{minipage}{\textwidth}
\label{tab:notation}%
  \centering
  \renewcommand\arraystretch{1.25}
  \resizebox{0.95\textwidth}{!}{
    \begin{tabular}{
>{\raggedright\arraybackslash}p{0.28\textwidth}
>{\raggedright\arraybackslash}p{0.65\textwidth}
}
    \toprule
    \textbf{Notations} & \textbf{Descriptions} \\
    \midrule
    \multicolumn{2}{@{}l}{\textit{Graph Domains and Few-shot Adaptation}}\\
    $G_i=(\mathcal{V}_i,\mathcal{E}_i)$, $\mathbf{A}_i$, $\mathbf{X}_i$, $\mathbf{H}_i$
    &
    Graph, node/edge sets, adjacency, input features, and hidden representations.\\

    $N_i$, $d_i$, $d_h$
    &
    Node number, input dimension, and hidden dimension.\\

    $\mathcal{G}^{\mathcal{S}}$, $\mathcal{D}^{\mathcal{S}}$, $\mathcal{Y}^{\mathcal{S}}$, $n$
    &
    Source graphs, domains, labels, and graph number.\\

    $D^{\mathcal{T}}$, $m$, $C^{\mathcal{T}}$
    &
    Target domain, support size, and class number.\\

    $h_{\boldsymbol{\Theta}}=g_{\boldsymbol{\phi}}\circ f_{\boldsymbol{\theta}}$,
    $\boldsymbol{\Theta}^{\star}=\{\boldsymbol{\theta}^{\star},\boldsymbol{\phi}^{\star}\}$
    &
    GFM encoder-head composition and frozen pre-trained parameters.\\

    $\mathbf{h}_v$, $\mathbf{h}_{v^+}$, $\{\mathbf{h}_{v_j^-}\}_{j=1}^{K_{\text{neg}}}$, $t$, $\mathcal{L}_{\text{pre}}$
    &
    Anchor, positive/negative representations, temperature, and pre-training loss.\\

    \midrule
    \multicolumn{2}{@{}l}{\textit{Structural-Entropy Token Discovery}}\\
    $\widetilde{\mathbf{X}}_i^{\mathcal{S}}\in\mathbb{R}^{N_i\times d}$, $d$
    &
    Aligned source features and shared feature dimension.\\

    $\mathcal{T}_i$, $\lambda$, $\alpha$, $S_\alpha$, $\operatorname{pa}(\alpha)$, $L$
    &
    Coding tree, root/node, represented graph unit, parent, and maximum height.\\

    $g_\alpha$, $\operatorname{vol}(S)$, $H_{\text{SE}}(G_i^{\mathcal{S}},\mathcal{T}_i)$, $\Pi_L(G_i^{\mathcal{S}})$
    &
    Boundary size, graph volume, structural entropy, and feasible coding trees.\\

    $P$, $\mathcal{C}_{P,\ell}$, $\mathcal{C}_P=\bigcup_{\ell=1}^{L}\mathcal{C}_{P,\ell}$
    &
    Parent context, scale-specific candidates, and multi-scale candidate family.\\

    $m_S$, $g_S$, $b(S)$, $\operatorname{depth}(S)$
    &
    Internal edges, boundary size, boundary exposure, and hierarchy depth.\\

    $q_{\text{SE}}(S)$, $\eta$, $\widehat{S}$
    &
    Entropy surrogate, depth weight, and selected candidate.\\

    $h_{\text{SE}}(S|P)$, $A(S|P)$
    &
    Local structural entropy and relative-scale factor.\\

    $S_{\mathcal{C}}^\star$, $S^\star$, $a_-$, $a_+$, $\kappa$, $\epsilon$
    &
    Restricted/unrestricted optima, scale bounds, distortion factor, and coverage error.\\

    \midrule
    \multicolumn{2}{@{}l}{\textit{Token Context Learning and Observed Memory}}\\
    $\tau$, $S_\tau$, $G_i^{\mathcal{S}}[S_\tau]$, $\widetilde{\mathbf{X}}_i^{\mathcal{S}}[S_\tau]$
    &
    Graph token, induced node set, topology, and feature context.\\

    $\boldsymbol{\psi}$, $\mathbf{h}_\tau\in\mathbb{R}^{d_\tau}$, $d_\tau$
    &
    Token encoder, token embedding, and embedding dimension.\\

    $\mathbf{r}_\tau$
    &
    Token size, internal edges, density, boundary exposure, and entropy score.\\

    $\mathbf{c}_\tau^{\text{str}}=(c_\tau^{\text{domain}},c_\tau^{\text{scale}},c_\tau^{\text{proto}})$
    &
    Token domain, structural scale, and unsupervised prototype.\\

    $\mathcal{L}_{\text{rec}}$, $\mathcal{L}_{\text{con}}$, $\mathcal{L}_{\text{tok}}$, $\lambda_1$
    &
    Reconstruction, contrastive, and token losses with contrastive weight.\\

    $\mathcal{K}$, $\ell$, $\mathcal{M}_{\text{obs}}^{\mathcal{S}}$
    &
    Discovered scales, scale index, and observed token memory.\\

    \midrule
    \multicolumn{2}{@{}l}{\textit{Conditional Token Flow and Target Generation}}\\
    $\mathbf{u}_i^{\mathcal{S}}$, $d_{\text{ctx}}$, $\operatorname{Pool}(\cdot)$, $\operatorname{Proj}_{d_{\text{ctx}}}(\cdot)$
    &
    Source graph context, context dimension, pooling, and projection.\\

    $\boldsymbol{\gamma}$, $\boldsymbol{\xi}_\tau$
    &
    Condition encoder and unified flow condition.\\

    $s$, $\boldsymbol{\epsilon}$, $\mathbf{z}_s$
    &
    Flow time, Gaussian noise, and intermediate token state.\\

    $\mathbf{v}_{\boldsymbol{\omega}}$, $\boldsymbol{\omega}$, $\mathcal{L}_{\text{flow}}$
    &
    Velocity field, its parameters, and flow-matching loss.\\

    $J_f$, $B_f$
    &
    Flow optimization steps and batch size.\\

    $\mathbf{u}^{\mathcal{T}}$, $\mathbf{h}_u^{\mathcal{T}}$
    &
    Target-support context and support-instance representation.\\

    $K_\ell$, $\mathbf{c}_{\ell,k}^{\text{str}}$, $\boldsymbol{\xi}_{\ell,k}^{\mathcal{T}}$
    &
    Retrieved anchors, structural coordinates, and target flow conditions.\\

    $\mathbf{z}_{\ell,k}(s)$, $\widehat{\mathbf{h}}_{\ell,k}^{\mathcal{T}}$
    &
    Target flow trajectory and generated token embedding.\\

    $\mathcal{M}_{\text{rtrv}}^{\mathcal{T}}$, $\mathcal{M}_{\text{gen}}^{\mathcal{T}}$,
    $\mathcal{M}^{\mathcal{T}}$, $N_{\mathcal{M}}$
    &
    Retrieved, generated, and combined memories with target-memory size.\\

    \midrule
    \multicolumn{2}{@{}l}{\textit{Sparse-attentive Prompt Adaptation}}\\
    $\mathcal{S}_k^{\mathcal{T}}$, $\mathbf{h}_k^{\mathcal{T}}$
    &
    Class-$k$ support set and frozen prototype.\\

    $\mathbf{m}_j^{\mathcal{T}}$, $\overline{\mathbf{m}}_j^{\mathcal{T}}$,
    $\overline{\mathbf{M}}^{\mathcal{T}}$, $\mathbf{W}_{\text{mem}}$
    &
    Memory token, projected token/memory, and projection matrix.\\

    $\mathbf{W}_Q$, $\mathbf{W}_K$, $\mathbf{W}_V$, $\alpha_{kj}$, $\mathbf{o}_k^{\mathcal{T}}$, $K$
    &
    Attention projections, sparse weight, class context, and retained token number.\\

    $\mathcal{P}_{\boldsymbol{\Omega}}$, $\boldsymbol{\Omega}$,
    $\mathbf{p}_k^{\text{tok}}$, $\mathbf{P}_{\text{tok}}^{\mathcal{T}}$
    &
    Prompt generator, adaptive parameters, class prompt, and prompt bank.\\

    $\mathbf{W}_F$, $\widetilde{\mathbf{h}}_u^{\mathcal{T}}$, $\widetilde{\mathbf{h}}_k^{\mathcal{T}}$
    &
    Fusion projection, adapted instance representation, and class prototype.\\

    $\mathcal{R}_{\text{entro}}$, $\mathcal{R}_{\mathbf{p}}$, $\lambda_2$, $\lambda_3$
    &
    Entropy/prompt regularizers and their weights.\\

    $\mathcal{L}_{\text{ftn}}$, $J_a$, $\widehat{\mathcal{Y}}^{\mathcal{T}}$
    &
    Adaptation objective, adaptation steps, and query predictions.\\
    \bottomrule
    \end{tabular}%
}
\end{minipage}

\clearpage
\section{Algorithms and Complexity Analysis}
\label{sec:alg}
We illustrate the main pipeline of pre-training and fine-tuning \modelname~in Algorithms~\ref{alg:source_token_memory} to \ref{alg:prompt_adaptation}.
Next, we theoretically analyze their computational complexity, respectively.

\subsection{Pre-training and Token Memory Construction}
\begin{algorithm}[h]
\caption{Pre-training and Token Memory Construction}
\label{alg:source_token_memory}
\begin{algorithmic}[1]
\REQUIRE Source graphs $\mathcal{G}^{\mathcal{S}}$, maximum hierarchy depth $L$, hyper-parameters $\eta$ and $\lambda_1$.
\ENSURE Pre-trained $f_{\boldsymbol{\theta}}^\star$, token encoder $\boldsymbol{\psi}^\star$, memory $\mathcal{M}_{\text{obs}}^{\mathcal{S}}$.

\STATE Optimize the backbone of GFM by the pre-training objective $\mathcal{L}_{\text{pre}}\gets$ Eq.~\eqref{eq:gfm_pretraining}, and freeze its parameter $\boldsymbol{\theta}^\star$;
\STATE Initialize the discovered token set $\mathcal{U}\gets\emptyset$;
\FORALL{$G_i^{\mathcal{S}}\in\mathcal{G}^{\mathcal{S}}$}
    \STATE Align source features $\mathbf{X}_i^{\mathcal{S}}$ into $\widetilde{\mathbf{X}}_i^{\mathcal{S}}$;
    \STATE Construct hierarchical candidates by community partitioning, recursive refinement, and ego neighbors;
    \FORALL{parent contexts $P$}
        \STATE Collect multi-scale candidates $\mathcal{C}_P=\bigcup_{\ell=1}^{L}\mathcal{C}_{P,\ell}$;
        \FORALL{candidates $S\in\mathcal{C}_P$}
            \STATE Evaluate the entropy surrogate $q_{\text{SE}}(S)\gets$ Eq.~\eqref{eq:entropy_surrogate};
        \ENDFOR
        \STATE Select candidate: $\widehat{S}\gets\arg\min_{S\in\mathcal{C}_P}q_{\text{SE}}(S)$;
        \STATE Instantiate the graph token $\tau\gets$ Eq.~\eqref{eq:token_embedding} from $\widehat{S}$;
        \STATE Record its structural attributes $\mathbf{r}_\tau\gets$ Eq.~\eqref{eq:token_attributes};
        \STATE Assign $c_\tau^{\text{domain}}=i$ and $c_\tau^{\text{scale}}=\operatorname{depth}(\widehat{S})$;
        \STATE Add to the token set $\mathcal{U}\gets\mathcal{U}\cup\{\tau\}$;
    \ENDFOR
\ENDFOR
\STATE Initialize token encoder and obtain $\mathbf{h}_\tau\gets$ Eq.~\eqref{eq:token_embedding};
\STATE Assign $c_\tau^{\text{proto}}$ by unsupervised clustering of $\{\mathbf{h}_\tau\}$;
\STATE Assemble the structural coordinate $\mathbf{c}_\tau^{\text{str}}\gets$ Eq.~\eqref{eq:structural_coordinate};
\STATE Optimize the token encoder by $\mathcal{L}_{\text{tok}}\gets$ Eq.~\eqref{eq:token_objective};
\STATE Re-encode all discovered tokens using $\boldsymbol{\psi}^\star$;
\STATE Organize encoded tokens to memory $\mathcal{M}_{\text{obs}}^{\mathcal{S}}\gets$ Eq.~\eqref{eq:observed_token_memory};
\RETURN $f_{\boldsymbol{\theta}}^\star$, $\boldsymbol{\psi}^\star$, $\mathcal{M}_{\text{obs}}^{\mathcal{S}}$.
\end{algorithmic}
\end{algorithm}

\textbf{Notations.}
Let $n=|\mathcal{G}^{\mathcal{S}}|$ be the number of source graphs. Let $|\mathcal{V}|$ and $|\mathcal{E}|$ denote their average numbers of nodes and edges. Let $d_{\text{in}}$, $d$, $d_h$, and $d_\tau$ denote the original feature, aligned feature, hidden, and token dimensions. Let $N_{\text{cand}}=\sum_{i,P}|\mathcal{C}_P|$ be the total number of evaluated candidates and $N_{\text{obs}}=|\mathcal{M}_{\text{obs}}^{\mathcal{S}}|$ the number of selected tokens. Let $|\mathcal{V}_\tau|$ and $|\mathcal{E}_\tau|$ be the average numbers of nodes and edges in a token.

\begin{itemize}[leftmargin=*]
    \item GFM pre-training: $\mathcal{O}(E_{\text{pre}}n[|\mathcal{V}|dd_h+L_g(|\mathcal{E}|d_h+|\mathcal{V}|d_h^2)+|\mathcal{V}|K_{\text{neg}}d_h])$,
    where $E_{\text{pre}}$, $L_g$, and $K_{\text{neg}}$ are the pre-training epochs, GFM layers, and negative samples per anchor.
    \item Feature alignment by truncated SVD:
    $\mathcal{O}(n|\mathcal{V}|d_{\text{in}}d)$.
    Text embeddings are treated as precomputed feature inputs.
    \item Candidate construction:
    $\mathcal{O}(nI_{\text{part}}L(|\mathcal{V}|+|\mathcal{E}|))$, where $I_{\text{part}}$ denotes the partition and refinement passes.
    \item Surrogate calculation and candidate selection:
    $\mathcal{O}(N_{\text{cand}})$, assuming $m_S$ and $g_S$ are recorded during construction.
    \item Token instantiation:
    $\mathcal{O}(N_{\text{obs}}(|\mathcal{V}_\tau|+|\mathcal{E}_\tau|))$.
    \item Prototype assignment:
    $\mathcal{O}(I_{\text{proto}}N_{\text{obs}}K_{\text{proto}}d_\tau)$, where $I_{\text{proto}}$ and $K_{\text{proto}}$ denote the clustering iterations and prototypes.
    \item Token encoding and optimization: $\mathcal{O}((E_{\text{tok}}+2)N_{\text{obs}}\mathcal{C}_{\psi}+E_{\text{tok}}N_{\text{obs}}B_{\text{tok}}d_\tau)$, where the additional terms correspond to initial encoding and final re-encoding, and:
    \begin{equation*}
    \mathcal{C}_{\psi}
    =
    \mathcal{O}\left(
    |\mathcal{V}_\tau|dd_h
    +
    L_\psi
    \left(
    |\mathcal{E}_\tau|d_h
    +
    |\mathcal{V}_\tau|d_h^2
    \right)
    +
    d_hd_\tau
    \right),
    \end{equation*}
    where $E_{\text{tok}}$, $B_{\text{tok}}$, and $L_\psi$ denote the token-training epochs, batch size, and token-encoder layers.

    \item Token-memory organization:
    $\mathcal{O}(N_{\text{obs}})$.
\end{itemize}

The overall complexity of Algorithm~\ref{alg:source_token_memory} is:
\begin{align*}
\mathcal{C}_{\text{pre}}
=\mathcal{O}\Big(
&E_{\text{pre}}n
\left[
|\mathcal{V}|dd_h
+
L_g
\left(
|\mathcal{E}|d_h
+
|\mathcal{V}|d_h^2
\right)
+
|\mathcal{V}|K_{\text{neg}}d_h
\right]\\
&+
n|\mathcal{V}|d_{\text{in}}d
+
nI_{\text{part}}L(|\mathcal{V}|+|\mathcal{E}|)
+
N_{\text{cand}}\\
&+
N_{\text{obs}}(|\mathcal{V}_\tau|+|\mathcal{E}_\tau|)
+
I_{\text{proto}}N_{\text{obs}}K_{\text{proto}}d_\tau\\
&+
(E_{\text{tok}}+2)N_{\text{obs}}\mathcal{C}_{\psi}
+
E_{\text{tok}}N_{\text{obs}}B_{\text{tok}}d_\tau
\Big).
\end{align*}

When feature dimensions, layer number, and negative-sampling size are treated as small constants, it reduces to:
\begin{align}
\mathcal{C}_{\text{pre}}
=\mathcal{O}\big(
&E_{\text{pre}}n(|\mathcal{V}|+|\mathcal{E}|)
+
nI_{\text{part}}L(|\mathcal{V}|+|\mathcal{E}|)\notag\\
&+
N_{\text{cand}}
+
E_{\text{tok}}N_{\text{obs}}
(|\mathcal{V}_\tau|+|\mathcal{E}_\tau|)
\big).
\label{eq:complexity_pretraining}
\end{align}
Thus, pre-training scales approximately linearly with the source graphs, evaluated structural candidates, and retained token subgraphs. This stage is performed offline only once.

\subsection{Conditional Token Flow Learning}
\begin{algorithm}[h]
\caption{Conditional Token Flow Learning}
\label{alg:flow_learning}
\begin{algorithmic}[1]
\REQUIRE Observed token memory $\mathcal{M}_{\text{obs}}^{\mathcal{S}}$, source representations $\{\mathbf{H}_i^{\mathcal{S}}\}$, optimization steps $J_f$, batch size $B_f$.
\ENSURE Condition encoder $\boldsymbol{\gamma}^\star$, velocity field $\mathbf{v}_{\boldsymbol{\omega}^\star}$.

\FORALL{$G_i^{\mathcal{S}}\in\mathcal{G}^{\mathcal{S}}$}
    \STATE Summarize the source graph context $\mathbf{u}_i^{\mathcal{S}}\gets$ Eq.~\eqref{eq:flow_condition};
\ENDFOR
\FOR{$j=1$ to $J_f$}
    \STATE Sample a token batch $\mathcal{B}\subset\mathcal{M}_{\text{obs}}^{\mathcal{S}}$ with $|\mathcal{B}|=B_f$;
    \FORALL{$(\mathbf{h}_\tau,\mathbf{c}_\tau^{\text{str}})\in\mathcal{B}$}
        \STATE Encode the flow condition $\boldsymbol{\xi}_\tau\gets$ Eq.~\eqref{eq:flow_condition};
        \STATE Sample time $s\sim\mathcal{U}(0,1)$ and noise $\boldsymbol{\epsilon}\sim\mathcal{N}(\mathbf{0},\mathbf{I}_{d_\tau})$;
        \STATE Construct the probability path and calculate target velocity $(\mathbf{z}_s,\partial\mathbf{z}_s/\partial s)\gets$ Eq.~\eqref{eq:token_flow_path};
    \ENDFOR
    \STATE Evaluate flow-matching objective $\mathcal{L}_{\text{flow}}\gets$ Eq.~\eqref{eq:flow_matching_objective};
    \STATE Update the condition encoder $\boldsymbol{\gamma}$ and velocity field $\boldsymbol{\omega}$ by minimizing $\mathcal{L}_{\text{flow}}$;
\ENDFOR
\RETURN $\boldsymbol{\gamma}^\star$, $\mathbf{v}_{\boldsymbol{\omega}^\star}$.
\end{algorithmic}
\end{algorithm}

\textbf{Notations.}
Let $J_f$ and $B_f$ denote the optimization steps and batch size in Algorithm~\ref{alg:flow_learning}. Let $d_{\text{ctx}}$, $d_{\text{str}}$, and $d_f$ denote the context, structural-coordinate, and flow hidden dimensions. Let $L_f$ denote the number of linear layers in the velocity field. The costs of condition encoding and velocity evaluation are:
\begin{align*}
\mathcal{C}_{\gamma}
&=
\mathcal{O}\left(
d_{\text{str}}d_{\text{ctx}}
+
d_{\text{ctx}}^2
\right),\\
\mathcal{C}_{v}
&=
\mathcal{O}\left(
(d_\tau+d_{\text{ctx}}+1)d_f
+
(L_f-2)d_f^2
+
d_fd_\tau
\right).
\end{align*}

We analyze each component as follows:

\begin{itemize}[leftmargin=*]
    \item Context pooling and projection:
    $\mathcal{O}(n(|\mathcal{V}|d_h+d_hd_{\text{ctx}}))$.
    \item Condition encoding:
    $\mathcal{O}(J_fB_f\mathcal{C}_{\gamma})$.
    \item Noise sampling, probability-path construction, and target-velocity calculation:
    $\mathcal{O}(J_fB_fd_\tau)$.
    \item Flow-matching optimization:
    $\mathcal{O}(J_fB_f\mathcal{C}_{v})$.
\end{itemize}

The overall complexity of Algorithm~\ref{alg:flow_learning} is:
\begin{equation}
\mathcal{C}_{\text{flow}}
\!=\!
\mathcal{O}\left(
n(|\mathcal{V}|d_h\!+\!d_hd_{\text{ctx}})
\!+\!
J_fB_f
\left[
\mathcal{C}_{\gamma}
\!+\!
\mathcal{C}_{v}
\!+\!
d_\tau
\right]
\right)\!.
\label{eq:complexity_flow}
\end{equation}

With fixed embedding dimensions, this reduces to:
\begin{equation}
\mathcal{C}_{\text{flow}}
=
\mathcal{O}\left(
n|\mathcal{V}|
+
J_fB_f
\right).
\label{eq:complexity_flow_reduced}
\end{equation}
Equivalently, defining the effective epoch number as
$E_f=J_fB_f/N_{\text{obs}}$ requires a token-processing cost of
$\mathcal{O}(E_fN_{\text{obs}})$.
Therefore, conditional flow learning scales linearly with the number of processed token samples and is performed offline.

\subsection{Target-conditioned Online Token Generation}
\begin{algorithm}[h]
\caption{Target-conditioned Online Token Generation}
\label{alg:online_generation}
\begin{algorithmic}[1]
\REQUIRE Target graph $G^{\mathcal{T}}$ (for node classification) or $\{G^{\mathcal{T}}\}$ (for graph classification), support set $\{(u_i,Y _i)\}_{i=1}^{m}$, observed memory $\mathcal{M}_{\text{obs}}^{\mathcal{S}}$, frozen $f_{\boldsymbol{\theta}}^\star$, $\boldsymbol{\gamma}^\star$, and $\mathbf{v}_{\boldsymbol{\omega}^\star}$.
\ENSURE Target token memory $\mathcal{M}^{\mathcal{T}}$.

\STATE Get target graph and support representations using $f_{\boldsymbol{\theta}}^\star$;
\STATE Aggregate the target-support context $\mathbf{u}^{\mathcal{T}}\gets$ Eq.~\eqref{eq:target_flow_context};
\STATE Initialize memories $\mathcal{M}_{\text{rtrv}}^{\mathcal{T}}\gets\emptyset$ and $\mathcal{M}_{\text{gen}}^{\mathcal{T}}\gets\emptyset$;
\FORALL{$\ell\in\mathcal{K}$}
    \STATE Retrieve routing anchors $\mathcal{R}_\ell=\{(\mathbf{h}_{\ell,k}^{\mathcal{S}},\mathbf{c}_{\ell,k}^{\text{str}})\}_{k=1}^{K_\ell}$;
    \STATE Add to retrieved memory $\mathcal{M}_{\text{rtrv}}^{\mathcal{T}}\gets\mathcal{M}_{\text{rtrv}}^{\mathcal{T}}\cup\{\mathbf{h}_{\ell,k}^{\mathcal{S}}\}_{k=1}^{K_\ell}$;
    \FOR{$k=1$ to $K_\ell$}
        \STATE Construct the target flow condition $\boldsymbol{\xi}_{\ell,k}^{\mathcal{T}}\gets$ Eq.~\eqref{eq:target_flow_condition};
        \STATE Sample the initial token state $\mathbf{z}_{\ell,k}(0)\sim\mathcal{N}(\mathbf{0},\mathbf{I}_{d_\tau})$;
        \STATE Integrate the conditional flow, and obtain the generated token $\widehat{\mathbf{h}}_{\ell,k}^{\mathcal{T}}\gets$ Eq.~\eqref{eq:online_token_generation};
        \STATE Add the generated token to the generated memory $\mathcal{M}_{\text{gen}}^{\mathcal{T}}\gets\mathcal{M}_{\text{gen}}^{\mathcal{T}}\cup\{\widehat{\mathbf{h}}_{\ell,k}^{\mathcal{T}}\}$;
    \ENDFOR
\ENDFOR
\STATE Combine into the target memory $\mathcal{M}^{\mathcal{T}}\gets$ Eq.~\eqref{eq:target_token_memory};
\RETURN Target token memory $\mathcal{M}^{\mathcal{T}}$;
\end{algorithmic}
\end{algorithm}

\textbf{Notations.}
Let $|\mathcal{V}^{\mathcal{T}}|$ and $|\mathcal{E}^{\mathcal{T}}|$ denote the total numbers of nodes and edges in the target. Let $m$ denote the support-set size. Let $N_\ell$ denote the number of observed tokens at scale $\ell$, where $\sum_{\ell\in\mathcal{K}}N_\ell\!=\!N_{\text{obs}}$. Let
$N_g\!=\!\sum_{\ell\in\mathcal{K}}K_\ell$ be the number of generated tokens and $S_{\text{ode}}$ the numerical integration steps.

The encoding cost by the frozen GFM is:
\begin{equation*}
\mathcal{C}_{\text{GFM}}^{\mathcal{T}}
=
\mathcal{O}\left(
|\mathcal{V}^{\mathcal{T}}|dd_h
+
L_g
\left(
|\mathcal{E}^{\mathcal{T}}|d_h
+
|\mathcal{V}^{\mathcal{T}}|d_h^2
\right)
\right).
\end{equation*}

We analyze each component as follows:

\begin{itemize}[leftmargin=*]
    \item Target graph and support encoding:
    $\mathcal{O}(\mathcal{C}_{\text{GFM}}^{\mathcal{T}})$.
    \item Support context aggregation:
    $\mathcal{O}(|\mathcal{V}^{\mathcal{T}}|d_h+md_h+d_hd_{\text{ctx}})$.
    \item Routing-anchor retrieval: $\mathcal{O}(\sum_{\ell\in\mathcal{K}}N_\ell(d_\tau+\log K_\ell))$.
    \item Target condition construction:
    $\mathcal{O}(N_g\mathcal{C}_{\gamma})$.
    \item Noise sampling and memory insertion:
    $\mathcal{O}(N_gd_\tau)$.

    \item Conditional flow integration:
    $\mathcal{O}(N_gS_{\text{ode}}\mathcal{C}_{v})$.
\end{itemize}

The overall complexity of Algorithm~\ref{alg:online_generation} is:
\begin{align}
\mathcal{C}_{\text{gen}}
=\mathcal{O}\Big(
&\mathcal{C}_{\text{GFM}}^{\mathcal{T}}
+
|\mathcal{V}^{\mathcal{T}}|d_h
+
md_h
+
d_hd_{\text{ctx}}\notag\\
&+
\sum_{\ell\in\mathcal{K}}
N_\ell(d_\tau+\log K_\ell)
+
N_g\mathcal{C}_{\gamma}\notag\\
&+
N_gd_\tau
+
N_gS_{\text{ode}}\mathcal{C}_{v}
\Big).
\label{eq:complexity_generation}
\end{align}

With fixed dimensions, scale, ODE steps, this reduces to:
\begin{equation}
\mathcal{C}_{\text{gen}}
=
\mathcal{O}\left(
|\mathcal{V}^{\mathcal{T}}|
+
|\mathcal{E}^{\mathcal{T}}|
+
m
+
N_{\text{obs}}
+
N_gS_{\text{ode}}
\right).
\label{eq:complexity_generation_reduced}
\end{equation}
Therefore, target-conditioned generation is linear in the target graph, observed memory, and number of flow evaluations.

\subsection{Sparse-attentive Prompt Adaptation}
\begin{algorithm}[h]
\caption{Sparse-attentive Prompt Adaptation}
\label{alg:prompt_adaptation}
\begin{algorithmic}[1]
\REQUIRE Target graph $G^{\mathcal{T}}$ (for node classification) or $\{G^{\mathcal{T}}\}$ (for graph classification), support set $\{(u_i,Y _i)\}_{i=1}^{m}$, target memory $\mathcal{M}^{\mathcal{T}}$, frozen $f_{\boldsymbol{\theta}}^\star$, sparsity $K$, steps $J_a$.
\ENSURE Query predictions $\widehat{\mathcal{Y}}^{\mathcal{T}}$.

\STATE Cache target instance representations $\{\mathbf{h}_u^{\mathcal{T}}\}_{i=1}^m$ using $f_{\boldsymbol{\theta}}^\star$;
\STATE Initialize the prompt parameters $\boldsymbol{\Omega}$;
\FOR{$j=1$ to $J_a$}
    \STATE Project target memory into GFM representation space $\overline{\mathbf{M}}^{\mathcal{T}}\gets\operatorname{Stack}(\{\mathbf{W}_{\text{mem}}\mathbf{m}_j^{\mathcal{T}}\}_{j=1}^{N_{\mathcal{M}}})$;
    \FOR{$k=1$ to $C^{\mathcal{T}}$}
        \STATE Get support prototype $\mathbf{h}_k^{\mathcal{T}}\gets|\mathcal{S}_k^{\mathcal{T}}|^{-1}\sum_{u\in\mathcal{S}_k^{\mathcal{T}}}\mathbf{h}_u^{\mathcal{T}}$;
        \STATE Select class-specific token context $\mathbf{o}_k^{\mathcal{T}}\gets$ Eq.~\eqref{eq:sparse_token_attention};
        \STATE Generate the class-specific prompt $\mathbf{p}_k^{\text{tok}}\gets$ Eq.~\eqref{eq:token_prompt};
    \ENDFOR
    \STATE Stack prompts into the prompt bank $\mathbf{P}_{\text{tok}}^{\mathcal{T}}\gets$ Eq.~\eqref{eq:token_prompt};
    \FORALL{$u\in\{(u_i,Y _i)\}_{i=1}^{m}$}
        \STATE Inject the prompt context into $\widetilde{\mathbf{h}}_u^{\mathcal{T}}\gets$ Eq.~\eqref{eq:prompt_adaptation};
    \ENDFOR
    \STATE Aggregate into class prototypes $\{\widetilde{\mathbf{h}}_k^{\mathcal{T}}\}_{k=1}^{C^{\mathcal{T}}}$;
    \STATE Evaluate the adaptation objective $\mathcal{L}_{\text{ftn}}\gets$ Eq.~\eqref{eq:prompt_objective};
    \STATE Update only the prompt parameters $\boldsymbol{\Omega}$;
\ENDFOR
\STATE Reconstruct the prompt bank and prototypes using $\boldsymbol{\Omega}^\star$;
\FORALL{$q\in G^\mathcal{T}$ (or $\{G^\mathcal{T}\}$)~$\setminus\{(u_i,Y _i)\}_{i=1}^{m}$}
    \STATE Inject the learned prompt context $\widetilde{\mathbf{h}}_q^{\mathcal{T}}\gets$ Eq.~\eqref{eq:prompt_adaptation};
    \STATE Predict the query label $\widehat{Y}_q\gets\arg\max_k\langle\widetilde{\mathbf{h}}_q^{\mathcal{T}},\widetilde{\mathbf{h}}_k^{\mathcal{T}}\rangle$;
\ENDFOR
\RETURN $\widehat{\mathcal{Y}}^{\mathcal{T}}$;
\end{algorithmic}
\end{algorithm}

\textbf{Notations.}
Let $N_{\mathcal{M}}=|\mathcal{M}^{\mathcal{T}}|$ be the target-memory size, $C=C^{\mathcal{T}}$ be the target class number, and $N_q$ the number of query instances. Let $K$, $d_p$, and $J_a$ denote the sparsity level, prompt-generator hidden dimension, and adaptation steps.

Across support caching and query prediction, the frozen GFM backbone is evaluated once for each target instance. Its total encoding cost is denoted by $\mathcal{C}_{\text{GFM}}^{\mathcal{T}}$. For node classification, one target-graph encoding produces both support and query representations. For graph classification, this cost is summed over the target graph collection.

The cost of one prompt-adaptation step consists of:

\begin{itemize}[leftmargin=*]
    \item Target-memory projection:
    $\mathcal{O}(N_{\mathcal{M}}d_\tau d_h)$.

    \item Support-prototype construction:
    $\mathcal{O}(md_h)$.

    \item Memory and class attention projections:
    $\mathcal{O}((N_{\mathcal{M}}+C)d_h^2)$.

    \item Class-to-memory relevance evaluation:
    $\mathcal{O}(CN_{\mathcal{M}}d_h)$.

    \item Top-$K$ selection:
    $\mathcal{O}(CN_{\mathcal{M}}\log K+CKd_h)$.

    \item Class-specific prompt generation:
    $\mathcal{O}(Cd_hd_p)$.

    \item Support prompt injection:
    $\mathcal{O}((m+C)d_h^2+mCd_h)$.

    \item Adapted-prototype construction, classification, and regularization:
    $\mathcal{O}(mCd_h+Cd_h)$.
\end{itemize}

Denote the complexity of one adaptation step by:
\begin{align*}
\mathcal{C}_{a}
=\mathcal{O}\Big(
&N_{\mathcal{M}}d_\tau d_h
+
(N_{\mathcal{M}}+C)d_h^2
+
CN_{\mathcal{M}}d_h\\
&+
CN_{\mathcal{M}}\log K
+
CKd_h
+
Cd_hd_p\\
&+
(m+C)d_h^2
+
mCd_h
\Big).
\end{align*}

Algorithm~\ref{alg:prompt_adaptation} performs $J_a$ optimization steps and one additional forward pass to reconstruct the final prompt bank and adapted prototypes. Its support-adaptation cost is therefore:
\begin{equation}
\mathcal{C}_{\text{support}}
=
\mathcal{O}\left(
(J_a+1)\mathcal{C}_{a}
\right).
\label{eq:complexity_support_adaptation}
\end{equation}

The query prompt injection and  prediction cost:
\begin{equation}
\mathcal{C}_{\text{query}}
=
\mathcal{O}\left(
(N_q+C)d_h^2
+
N_qCd_h
\right).
\label{eq:complexity_query}
\end{equation}

The overall complexity of Algorithm~\ref{alg:prompt_adaptation} is:
\begin{equation}
\mathcal{C}_{\text{ftn}}
=
\mathcal{O}\left(
\mathcal{C}_{\text{GFM}}^{\mathcal{T}}
+
(J_a+1)\mathcal{C}_{a}
+
\mathcal{C}_{\text{query}}
\right).
\label{eq:complexity_finetuning}
\end{equation}

With fixed dimensions, class number, this reduces to:
\begin{equation}
\mathcal{C}_{\text{ftn}}
\!=\!
\mathcal{O}\left(
|\mathcal{V}^{\mathcal{T}}|
\!+\!
|\mathcal{E}^{\mathcal{T}}|
\!+\!
(J_a+1)(N_{\mathcal{M}}\!+\!m)
\!+\!
N_q
\right).
\label{eq:complexity_finetuning_reduced}
\end{equation}
Although only $K$ tokens contribute to each class context, relevance scores are evaluated over the complete target memory. Sparse attention is therefore linear in $N_{\mathcal{M}}$ during selection, while reducing aggregation from $N_{\mathcal{M}}$ to $K$ selected tokens.

\subsection{Overall Computational Complexity}
\modelname~is optimized in separate stages. Its offline complexity is: $\mathcal{C}_{\text{offline}}
=
\mathcal{C}_{\text{pre}}
+
\mathcal{C}_{\text{flow}}$.
When Algorithms~\ref{alg:online_generation} and~\ref{alg:prompt_adaptation} are executed consecutively, their frozen target representations can be shared. The GFM encoding cost is therefore counted only once. The per-episode online complexity reduces to:
\begin{align}
\mathcal{C}_{\text{online}}
=\mathcal{O}\big(
&|\mathcal{V}^{\mathcal{T}}|
+
|\mathcal{E}^{\mathcal{T}}|
+
m
+
N_{\text{obs}}
+
N_gS_{\text{ode}}\notag\\
&+
(J_a+1)(N_{\mathcal{M}}+m)
+
N_q
\big).
\label{eq:complexity_online}
\end{align}

To summarize, the offline stage scales approximately linearly with the source graphs, structural candidates, and processed token samples. The online stage scales linearly with the target graph, observed and target token memories, flow evaluations, and episode size. Only the lightweight prompt parameters $\boldsymbol{\Omega}$ are differentiated during target adaptation.

\section{Proofs}
\label{sec:proof}

\subsection{Proof of Proposition~\ref{prop:entropy_surrogate}}
\label{sec:surrogate_proof}

We first restate Proposition~\ref{prop:entropy_surrogate} for reference.

\noindent \textbf{Proposition 1} (\textbf{Constant-factor Entropy Surrogate})\textbf{.}
Suppose $m_S\!\!+\!g_S\!>\!0$ and $0\!<a_-\!\leqslant A(S | P)\!\leqslant\! a_+$ for all $S\!\in\!\mathcal{C}_P$:
\begin{equation}
\frac{a_-}{2}b(S)
\leqslant
h_{\text{SE}}(S | P)
\leqslant
a_+b(S).
\notag
\end{equation}

\begin{proof}
The coding-tree structural entropy assigns each unit $S$ a local contribution determined by its boundary and relative volume~\cite{li2016structural}. According to Eq.~\eqref{eq:local_entropy}:
\begin{equation}
h_{\text{SE}}(S|P)
=
A(S|P)\frac{g_S}{\operatorname{vol}(S)}.
\label{eq:proof_local_entropy}
\end{equation}
The internal edges of $S$ contribute twice to its volume, while boundary edges contribute once. Hence:
\begin{equation}
\operatorname{vol}(S)=2m_S+g_S.
\label{eq:proof_token_volume}
\end{equation}
In contrast, the denominator of $b(S)$ is $m_S+g_S$. Then:
\begin{align}
\frac{g_S}{\operatorname{vol}(S)}
=
\frac{g_S}{2m_S+g_S}
&=
\frac{g_S}{m_S+g_S}
\frac{m_S+g_S}{2m_S+g_S}\notag\\
&=
b(S)\frac{m_S+g_S}{2m_S+g_S}.
\label{eq:proof_boundary_relation}
\end{align}
As $m_S$ and $g_S$ are non-negative edge counts and $m_S\!+\!g_S>0$:
\begin{equation}
\frac{1}{2}
\leqslant
\frac{m_S+g_S}{2m_S+g_S}
\leqslant
1.
\label{eq:proof_volume_ratio}
\end{equation}
The left inequality follows from
$2(m_S\!+\!g_S)\geqslant 2m_S+g_S$, while the right follows from
$m_S+g_S\!\leqslant\!2m_S+g_S$. Combining Eq.~\eqref{eq:proof_boundary_relation} and Eq.~\eqref{eq:proof_volume_ratio} gives:
\begin{equation}
\frac{1}{2}b(S)
\leqslant
\frac{g_S}{\operatorname{vol}(S)}
\leqslant
b(S).
\label{eq:proof_boundary_sandwich}
\end{equation}
Replacing the volume-normalized boundary ratio by $b(S)$ introduces at most a factor of two. Finally, multiplying Eq.~\eqref{eq:proof_boundary_sandwich} by $A(S|P)$ and applying
$a_-\leqslant A(S|P)\leqslant a_+$ yields:
\begin{equation}
\frac{a_-}{2}b(S)
\leqslant
h_{\text{SE}}(S|P)
\leqslant
a_+b(S).
\end{equation}
Therefore, $b(S)$ is a constant-factor surrogate for the local structural entropy. We conclude the proof.
\end{proof}

\subsection{Proof of Proposition~\ref{prop:approximation_error}}
\label{sec:error_proof}

We first restate Proposition~\ref{prop:approximation_error} for reference.

\noindent \textbf{Proposition 2} (\textbf{Approximation Error Upper Bound})\textbf{.}
Suppose $\operatorname{depth}(S)\leqslant L$ for all $S\in\mathcal{C}_P$.
The total approximation error
$\epsilon=h_{\text{SE}}(\widehat{S} | P)-h_{\text{SE}}(S^\star | P)$ is upper bounded by:
\begin{equation}
\epsilon
\leqslant
(\kappa-1)h_{\text{SE}}(S^\star | P)
+\kappa\epsilon_\text{cov}
+a_+\cdot\eta L,
\quad
\kappa=\frac{2a_+}{a_-},
\notag
\end{equation}
where $\widehat{S}\!=\!\arg\min_{S\in\mathcal{C}_P}q_{\text{SE}}(S)$ is the candidate selected by the surrogate objective,
$\epsilon_\text{cov}\!=\!h_{\text{SE}}(S_{\mathcal{C}}^\star | P)\!-\!h_{\text{SE}}(S^\star | P)$ denotes the candidate-coverage error,
$\kappa$ quantifies the distance between $b(S)$ and $h_{\text{SE}}(S | P)$, where a smaller $\kappa$ indicates a tighter error approximation, and vice versa.

\begin{proof}
We compare the surrogate solution $\widehat{S}$ with the unrestricted entropy optimum $S^\star$ through the candidate-restricted optimum $S_{\mathcal{C}}^\star$. Specifically, surrogate optimality first relates $\widehat{S}$ to $S_{\mathcal{C}}^\star$. Proposition~\ref{prop:entropy_surrogate} converts this relation from boundary exposure to structural entropy. The remaining gap between $S_{\mathcal{C}}^\star$ and $S^\star$ is exactly the candidate-coverage error.

By construction, $\eta\geqslant0$, $\mathcal{C}_P\subseteq\mathcal{F}_P$, and
$0\leqslant\operatorname{depth}(S)\leqslant L$ for every $S\in\mathcal{C}_P$. For brevity, define:
\begin{equation}
h(S)=h_{\text{SE}}(S\mid P),
\quad
d(S)=\operatorname{depth}(S).
\label{eq:proof2_abbreviation}
\end{equation}

Since $\widehat{S}$ minimizes
$q_{\text{SE}}(S)=b(S)+\eta d(S)$ over $\mathcal{C}_P$, and
$S_{\mathcal{C}}^\star\in\mathcal{C}_P$, its optimality gives:
\begin{equation}
b(\widehat{S})+\eta d(\widehat{S})
\leqslant
b(S_{\mathcal{C}}^\star)+\eta d(S_{\mathcal{C}}^\star).
\label{eq:proof2_surrogate_optimality}
\end{equation}
Rearranging Eq.~\eqref{eq:proof2_surrogate_optimality} yields:
\begin{align}
b(\widehat{S})
&\leqslant
b(S_{\mathcal{C}}^\star)
+
\eta
\left[
d(S_{\mathcal{C}}^\star)-d(\widehat{S})
\right]\notag\\
&\leqslant
b(S_{\mathcal{C}}^\star)+\eta L,
\label{eq:proof2_depth_bound}
\end{align}
where the last inequality follows from $\eta\geqslant0$,
$d(S_{\mathcal{C}}^\star)\leqslant L$, and
$d(\widehat{S})\geqslant0$. Therefore, the additional error introduced by depth regularization is bounded by $\eta L$ in the surrogate space.

We next convert the surrogate comparison into structural entropy. By Proposition~\ref{prop:entropy_surrogate}:
\begin{align}
&h(\widehat{S})
\leqslant
a_+b(\widehat{S}),
\\
&b(S_{\mathcal{C}}^\star)
\leqslant
\frac{2}{a_-}h(S_{\mathcal{C}}^\star).
\label{eq:proof2_entropy_conversion}
\end{align}
Combining Eq.~\eqref{eq:proof2_depth_bound} and Eq.~\eqref{eq:proof2_entropy_conversion}, we obtain:
\begin{align}
h(\widehat{S})
&\leqslant
a_+
\left[
b(S_{\mathcal{C}}^\star)+\eta L
\right]\notag\\
&\leqslant
\frac{2a_+}{a_-}h(S_{\mathcal{C}}^\star)
+
a_+\eta L\notag\\
&=
\kappa h(S_{\mathcal{C}}^\star)
+
a_+\eta L,
\label{eq:proof2_candidate_bound}
\end{align}
where $\kappa=2a_+/a_-$ measures the distortion caused by replacing structural entropy with the boundary surrogate.

As $\mathcal{C}_P\subseteq\mathcal{F}_P$, restricting the feasible family cannot produce a lower entropy than the unrestricted optimum. Hence:
\begin{align}
&\epsilon_{\text{cov}}
=
h(S_{\mathcal{C}}^\star)-h(S^\star)
\geqslant0,
\\
&h(S_{\mathcal{C}}^\star)
=
h(S^\star)+\epsilon_{\text{cov}}.
\label{eq:proof2_coverage_error}
\end{align}
Substituting Eq.~\eqref{eq:proof2_coverage_error} into Eq.~\eqref{eq:proof2_candidate_bound} and subtracting $h(S^\star)$ from both sides gives:
\begin{align}
\epsilon
&=
h(\widehat{S})-h(S^\star)\notag\\
&\leqslant
\kappa
\left[
h(S^\star)+\epsilon_{\text{cov}}
\right]
+
a_+\eta L
-
h(S^\star)\notag\\
&=
(\kappa-1)h(S^\star)
+
\kappa\epsilon_{\text{cov}}
+
a_+\eta L.
\label{eq:proof2_final_bound}
\end{align}
The upper bound explicitly separates the three approximation terms, which capture the surrogate distortion, candidate-coverage error, and depth regularization, respectively. They justify the use of tractable candidate selection as a bounded approximation to the combinatorial structural-entropy minimization. We conclude the proof.
\end{proof}
\section{Experiment Details}
\label{sec:exp_detail}
In this section, we present experimental details.

\begin{table*}[!t]
  \centering
  \resizebox{\textwidth}{!}{
    \begin{tabular}{llrrrrr}
    \toprule
    \textbf{Dataset} & \textbf{Domain} & $\#$ \textbf{Node} & $\#$ \textbf{Edge} & \makecell[r]{$\#$ \textbf{Feature}\\\textbf{Dimension}} & $\#$ \textbf{Class} & \textbf{Avg.} $\#$ \textbf{Deg.} \\
    \midrule
    \texttt{Cora}~\cite{sen2008collective}  & Citation & 2,708 & 5,429 & 1,433 & 7     & 4.00\\
    \texttt{CiteSeer}~\cite{sen2008collective} & Citation & 3,186 & 4,277 & 3,703 & 6     & 2.68 \\
    \texttt{PubMed}~\cite{namata2012query} & Citation & 19,717 & 44,338 & 500   & 3     & 4.50 \\
    \texttt{ogbn-arXiv}~\cite{hu2020open} & Citation & 169,343 & 1,166,243 & 128   & 40     & 13.77 \\
    \midrule
    \texttt{ogbn-tech}~\cite{li2024zerog} & Co-purchase & 47,428 & 2,077,241 & 100   & 3    & 87.60 \\
    \texttt{ogbn-home}~\cite{li2024zerog} & Co-purchase & 9,790 & 131,841 & 100   & 5     & 26.93 \\
    \midrule
    \texttt{Wiki-CS}~\cite{mernyei2020wiki} & Web Link & 11,701 & 216,123 & 300   & 10    & 36.94 \\
    \bottomrule
    \end{tabular}%
    }
  \caption{Source dataset statistics. For \texttt{ogbn-arXiv}, we report the full benchmark here and describe the evaluation subgraph in the text.}
  \label{tab:dataset}%
\end{table*}%

\subsection{Datasets}
\label{sec:exp_detail_data}

We use \textit{seven} graph benchmarks from \textit{three} domains to evaluate multi-domain pre-training and transfer. Rather than regarding every dataset as an independent domain, we group graphs according to their underlying data source and semantics. Table~\ref{tab:dataset} lists source feature dimensions. The model inputs concatenate two 32-dimensional projections for each node.

\textbf{Citation Domain.}
The citation domain contains four academic networks. In each graph, nodes correspond to papers, edges represent citation links, and labels indicate research topics or subject categories.
\begin{itemize}[leftmargin=*]
    \item \texttt{Cora}~\cite{sen2008collective}: Contains 2,708 machine learning papers assigned to 7 classes. Each paper is represented by a 1,433-dimensional bag-of-words vector, and the graph contains 5,429 citation links.
    \item \texttt{CiteSeer}~\cite{sen2008collective,li2024zerog}: Consists of 3,186 publications from 6 topics. Node attributes are 3,703-dimensional word-occurrence vectors, while 4,277 citation links form a relatively sparse graph.
    \item \texttt{PubMed}~\cite{namata2012query}: Includes 19,717 biomedical articles related to diabetes and 44,338 citation links. The articles are divided into 3 classes and represented by 500-dimensional TF-IDF features.
    \item \texttt{ogbn-arXiv}~\cite{hu2020open}: The source network contains 169,343 computer science papers and 1,166,243 citations. Our evaluation uses a subgraph with 67,737 papers and 183,496 directed citation links. Its labels correspond to subject areas, and each node has a 128-dimensional feature vector obtained by word2vec embeddings of title and abstract.
\end{itemize}

\textbf{Co-purchase Domain.}
We use two category-specific subgraphs derived from \texttt{ogbn-products}~\cite{hu2020open}. Nodes denote Amazon products, edges connect frequently co-purchased items, and labels represent product categories.
\begin{itemize}[leftmargin=*]
    \item \texttt{ogbn-tech}~\cite{li2024zerog}: Contains 47,428 technology products, 2,077,241 co-purchase edges, and 3 categories.
    \item \texttt{ogbn-home}~\cite{li2024zerog}: Contains 9,790 home products, 131,841 co-purchase edges, and 5 categories.
\end{itemize}

\textbf{Web Link Domain.}
\texttt{Wiki-CS}~\cite{mernyei2020wiki} is a Wikipedia hyperlink network containing 11,701 computer science articles and 216,123 links. Each article is represented by features extracted from its textual content and assigned to one of the 10 subject categories. This dataset provides a structurally and semantically distinct target domain from the citation and co-purchase networks.

\subsection{Baselines}
\label{sec:exp_detail_baseline}

We compare \modelname~with \textit{16} representative methods from four categories: vanilla GNNs, self-supervised graph pre-training, prompt-based graph adaptation, and multi-domain GFMs, which cover training from scratch, pre-training, parameter-efficient adaptation, and cross-domain transfer.

\textbf{Vanilla GNNs.}
These methods are trained directly on the target support set without source-domain pre-training.
\begin{itemize}[leftmargin=*]
    \item \texttt{GCN}~\cite{kipf2022semi} (backbone): Propagates and transforms features through normalized neighborhood aggregation. We use it as the backbone for both node and graph classification.
    \item \texttt{GAT}~\cite{velickovic2017graph}: Assigns data-dependent attention weights to neighboring nodes during message passing. It is evaluated on both node and graph classification.
\end{itemize}

\textbf{Self-Supervised Graph Pre-training.}
These methods learn representations from unlabeled source data by auxiliary self-supervised objectives before downstream adaptation.
\begin{itemize}[leftmargin=*]
    \item \texttt{DGI}~\cite{velickovic2018deep}: Learns node embeddings by maximizing agreement between local representations and a graph-level summary. It is used for node classification.
    \item \texttt{InfoGraph}~\cite{sun2020infograph}: Maximizes mutual information between graph-level representations and substructures. It is used for graph classification.
    \item \texttt{DSSL}~\cite{xiao2022decoupled}: Models neighborhood information through latent semantic variables, reducing its dependence on strict homophily assumptions. It is evaluated on both node and graph classification.
    \item \texttt{GraphACL}~\cite{xiao2024simple}: Adopts asymmetric graph contrastive learning without relying on handcrafted graph augmentations. Its design supports representation learning on both homophilic and heterophilic graphs, and it is evaluated on both tasks.
\end{itemize}

\textbf{Prompt-based Graph Adaptation.}
These methods adapt pre-trained graph encoders through lightweight learnable prompts while retaining most backbone parameters.
\begin{itemize}[leftmargin=*]
    \item \texttt{GraphPrompt}~\cite{liu2023graphprompt}: Casts pre-training and downstream graph tasks into a shared formulation and introduces task-specific prompts for few-shot adaptation. It is evaluated on both node and graph classification.
    \item \texttt{GPF}~\cite{fang2024universal}: Modifies input node features with learnable prompts and can therefore be applied to different pre-trained GNN architectures without changing their internal structures. It is evaluated on both tasks.
    \item \texttt{UniPrompt}~\cite{huang2026one}: Provides a unified prompt-learning framework compatible with arbitrary pre-trained models. It preserves the input graph while adapting the downstream classifier, enabling effective transfer across both in-domain and cross-domain settings.
\end{itemize}

\textbf{Multi-Domain GFMs.}
These methods pre-train graph models over multiple datasets or domains to improve transfer to previously unseen graph distributions.
\begin{itemize}[leftmargin=*]
    \item \texttt{GFT}~\cite{wang2024gft}: Represents message-passing computation trees as transferable graph tokens and builds a shared vocabulary across tasks and domains. This design improves cross-domain generalization while mitigating negative transfer.
    \item \texttt{SAMGPT}~\cite{yu2025samgpt}: Aligns structural patterns across text-free graph domains using structure tokens and transfers general and domain-specific knowledge through dual prompts. It is evaluated on both tasks.
    \item \texttt{GCOPE}~\cite{zhao2024all}: Jointly pre-trains on multiple datasets to capture shared structural patterns and incorporates mechanisms for reducing interference among domains. It is evaluated on both node and graph classification.
    \item \texttt{MDGFM}~\cite{wang2025multi}: Aligns topological information across domains by adaptively balancing features and structure while refining noisy graph connections. It further employs prompt tuning to support robust transfer to unseen homophilic and heterophilic graphs.
    \item \texttt{RiemannGFM}~\cite{sun2025riemanngfm}: Builds a shared structural vocabulary from trees and cycles and models their heterogeneous geometries in a product Riemannian manifold. This design enables cross-domain transfer without relying on textual attributes.
    \item \texttt{GRAVER}~\cite{yuan2025graver}: Constructs class-specific vocabularies from disentangled subgraph patterns and generative experts. It augments support samples with routed vocabulary contexts to improve the robustness and efficiency of cross-domain few-shot adaptation.
    \item \texttt{GAUGE}~\cite{sun2026common}: Models transferable graph structures through their functional behavior and intrinsic geometry. It constructs a neural vector bundle to align geometrically compatible local coordinates and introduces a Dirichlet objective to quantify transfer effort.
\end{itemize}

\begin{table*}[!t]
  \centering
  \setlength{\tabcolsep}{2.8pt}
  \resizebox{\linewidth}{!}{%
    \begin{tabular}{lcccccccccc}
      \toprule
      \multirow{2}[5]{*}{\textbf{Method}}
      & \multicolumn{3}{c}{\textbf{Pre-training}}
      & \multicolumn{1}{c}{\textbf{Representation}}
      & \multicolumn{2}{c}{\textbf{Generalization}}
      & \multicolumn{4}{c}{\textbf{Adaptation}} \\
      \cmidrule(r{1mm}){2-4}
      \cmidrule(r{1mm}){5-5}
      \cmidrule(r{1mm}){6-7}
      \cmidrule{8-11}
      & \makecell{self-\\[-0.5pt]supervised}
      & \makecell{multi-\\[-0.5pt]domain}
      & \makecell{feature\\[-0.5pt]alignment}
      & \makecell{graph\\[-0.5pt]tokenization}
      & \makecell{cross-\\[-0.5pt]domain}
      & \makecell{multi-level\\[-0.5pt]tasks}
      & \makecell{few-shot\\[-0.5pt]learning}
      & \makecell{generation-\\[-0.5pt]assisted}
      & \makecell{parameter-\\[-0.5pt]efficient}
      & \makecell{topology-\\[-0.5pt]preserving} \\
      \midrule
      \texttt{GCN}
      & $\ocircle$ & $\ocircle$ & $\ocircle$ & $\ocircle$ & $\ocircle$
      & $\ocircle$ & $\RIGHTcircle$ & $\ocircle$ & $\ocircle$ & $\CIRCLE$ \\
      \texttt{GAT}
      & $\ocircle$ & $\ocircle$ & $\ocircle$ & $\ocircle$ & $\ocircle$
      & $\ocircle$ & $\RIGHTcircle$ & $\ocircle$ & $\ocircle$ & $\CIRCLE$ \\
      \midrule
      \texttt{DGI}
      & $\CIRCLE$ & $\ocircle$ & $\ocircle$ & $\ocircle$ & $\RIGHTcircle$
      & $\ocircle$ & $\RIGHTcircle$ & $\ocircle$ & $\ocircle$ & $\CIRCLE$ \\
      \texttt{InfoGraph}
      & $\CIRCLE$ & $\ocircle$ & $\ocircle$ & $\RIGHTcircle$ & $\ocircle$
      & $\ocircle$ & $\RIGHTcircle$ & $\ocircle$ & $\ocircle$ & $\CIRCLE$ \\
      \texttt{DSSL}
      & $\CIRCLE$ & $\ocircle$ & $\ocircle$ & $\ocircle$ & $\ocircle$
      & $\ocircle$ & $\RIGHTcircle$ & $\ocircle$ & $\ocircle$ & $\CIRCLE$ \\
      \texttt{GraphACL}
      & $\CIRCLE$ & $\ocircle$ & $\ocircle$ & $\ocircle$ & $\ocircle$
      & $\ocircle$ & $\RIGHTcircle$ & $\ocircle$ & $\ocircle$ & $\CIRCLE$ \\
      \midrule
      \texttt{GraphPrompt}
      & $\CIRCLE$ & $\ocircle$ & $\ocircle$ & $\RIGHTcircle$ & $\ocircle$
      & $\CIRCLE$ & $\CIRCLE$ & $\ocircle$ & $\CIRCLE$ & $\CIRCLE$ \\
      \texttt{GPF}
      & $\RIGHTcircle$ & $\ocircle$ & $\ocircle$ & $\ocircle$ & $\ocircle$
      & $\CIRCLE$ & $\CIRCLE$ & $\ocircle$ & $\CIRCLE$ & $\CIRCLE$ \\
      \texttt{UniPrompt}
      & $\RIGHTcircle$ & $\ocircle$ & $\ocircle$ & $\ocircle$ & $\CIRCLE$
      & $\ocircle$ & $\CIRCLE$ & $\RIGHTcircle$ & $\CIRCLE$ & $\RIGHTcircle$ \\
      \midrule
      \texttt{GFT}
      & $\CIRCLE$ & $\CIRCLE$ & $\CIRCLE$ & $\CIRCLE$ & $\CIRCLE$
      & $\CIRCLE$ & $\CIRCLE$ & $\ocircle$ & $\ocircle$ & $\CIRCLE$ \\
      \texttt{GCOPE}
      & $\CIRCLE$ & $\CIRCLE$ & $\CIRCLE$ & $\ocircle$ & $\CIRCLE$
      & $\RIGHTcircle$ & $\CIRCLE$ & $\ocircle$ & $\RIGHTcircle$ & $\CIRCLE$ \\
      \texttt{SAMGPT}
      & $\CIRCLE$ & $\CIRCLE$ & $\CIRCLE$ & $\CIRCLE$ & $\CIRCLE$
      & $\CIRCLE$ & $\CIRCLE$ & $\ocircle$ & $\CIRCLE$ & $\CIRCLE$ \\
      \texttt{MDGFM}
      & $\CIRCLE$ & $\CIRCLE$ & $\CIRCLE$ & $\RIGHTcircle$ & $\CIRCLE$
      & $\ocircle$ & $\CIRCLE$ & $\RIGHTcircle$ & $\CIRCLE$ & $\RIGHTcircle$ \\
      \texttt{RiemannGFM}
      & $\CIRCLE$ & $\CIRCLE$ & $\RIGHTcircle$ & $\CIRCLE$ & $\CIRCLE$
      & $\CIRCLE$ & $\CIRCLE$ & $\ocircle$ & $\ocircle$ & $\CIRCLE$ \\
      \texttt{GRAVER}
      & $\CIRCLE$ & $\CIRCLE$ & $\CIRCLE$ & $\CIRCLE$ & $\CIRCLE$
      & $\CIRCLE$ & $\CIRCLE$ & $\CIRCLE$ & $\CIRCLE$ & $\ocircle$ \\
      \texttt{GAUGE}
      & $\CIRCLE$ & $\CIRCLE$ & $\RIGHTcircle$ & $\RIGHTcircle$ & $\CIRCLE$
      & $\CIRCLE$ & $\CIRCLE$ & $\ocircle$ & $\CIRCLE$ & $\CIRCLE$ \\
      \midrule
      \textbf{\modelname}~(ours)
      & $\CIRCLE$ & $\CIRCLE$ & $\CIRCLE$ & $\CIRCLE$ & $\CIRCLE$
      & $\CIRCLE$ & $\CIRCLE$ & $\CIRCLE$ & $\CIRCLE$ & $\CIRCLE$ \\
      \bottomrule
    \end{tabular}%
  }
  \caption{Capability comparison of baselines. Filled ($\CIRCLE$), half-filled ($\RIGHTcircle$), and empty circles ($\ocircle$) denote full, partial or indirect, and no support, respectively. A capability is marked as fully supported only when it is explicitly established. \modelname~is the only method that fully covers all comparison dimensions.}
  \label{tab:compare}
\end{table*}%

\subsection{Experimental Setting}
\label{sec:exp_detail_setting}
This section describes the few-shot evaluation protocol, ablations, representation visualization, and hyper-parameter analysis.

\textbf{Settings of Section~\ref{sec:rq1} (RQ1).}
For extreme few-shot classification, we consider the source-target configurations in Table~\ref{tab:res_node_graph_1_shot}. Under cross-dataset transfer, the source graphs include at least one dataset from the same domain as the target, together with auxiliary graphs from other domains. Under cross-domain transfer, all datasets belonging to the target domain are excluded from pre-training. For a $C^{\mathcal T}$-way $m$-shot task, we randomly sample $m$ labeled support instances per class and use the remaining instances as queries. Node classification is performed on individual nodes, while graph classification uses ego-graphs centered on target nodes and assigns each graph the label of its center node~\cite{yuan2025graver}. We report one-shot results for all seven configurations and $m$-shot results on representative cross-dataset and cross-domain targets. Each experiment is repeated 20 times with independently sampled support sets, and the mean accuracy and standard deviation are reported.

\textbf{Settings of Section~\ref{sec:rq2} (RQ2).}
We conduct ablation studies on representative cross-dataset and cross-domain settings for both node and graph classification. Specifically, node classification is evaluated on \texttt{CiteSeer} and \texttt{Wiki-CS}, while graph classification is evaluated on \texttt{PubMed} and \texttt{ogbn-arXiv}. We compare the complete \modelname~with the following variants:
\begin{itemize}[leftmargin=*]
    \item \textbf{\modelname~(\textit{w/o Scale}):}
    Replaces the multi-scale token discovery in Section~\ref{sec:tokenization} with the fixed-scale construction adopted by \texttt{GRAVER}. This variant evaluates whether graph structures at different resolutions provide complementary transferable contexts.
    \item \textbf{\modelname~(\textit{w/o Flow}):}
    Removes the conditional flow matching module in Section~\ref{sec:flow}. The target token memory contains only the retrieved source tokens $\mathcal M_{\text{rtrv}}^{\mathcal T}$, without the generated tokens $\mathcal M_{\text{gen}}^{\mathcal T}$.
    \item \textbf{\modelname~(\textit{w/o Sparse}):}
    Replaces the top-$K$ sparse attention in Section~\ref{sec:fine-tuning} with full attention over all retrieved and generated tokens. This variant examines whether selective token access reduces irrelevant knowledge transfer.
\end{itemize}

\textbf{Settings of Section~\ref{sec:rq3} (RQ3).}
We visualize the node representations before and after token-assisted fine-tuning on all seven target datasets using UMAP~\cite{mcinnes2018umap}. The nodes are colored according to their ground-truth classes. We further quantify class separability using the Silhouette score. For each sample, the score compares its average distance to samples from the same class with its minimum average distance to another class, and ranges from --1 to 1. A value closer to 1 indicates compact intra-class representations and clear inter-class separation, a value near 0 suggests overlapping classes, and a negative value indicates that samples are closer to another class than their assigned class. The reported score is averaged over all visualized samples.

\textbf{Settings of Section~\ref{sec:rq5} (RQ5).}
We examine four hyper-parameters on node classification of \texttt{Cora} under the cross-dataset setting. We vary one hyper-parameter at a time while fixing the others to their default values:
\begin{itemize}[leftmargin=*]
    \item $\boldsymbol{\lambda_1}$: Controls the contribution of the token contrastive objective in Eq.~\eqref{eq:token_objective}. We evaluate $\lambda_1\in\{$0.1, 0.3, 0.5, 0.7, 0.9$\}$ and use $\lambda_1=$~0.5 by default.
    \item $\boldsymbol{\lambda_2}$: Weights the entropy regularization term in Eq.~\eqref{eq:prompt_objective}, which encourages confident predictions during few-shot adaptation. We evaluate $\lambda_2\in\{$0, 0.2, 0.4, 0.6, 0.8$\}$ and use $\lambda_2=$~0.2 by default.
    \item $\boldsymbol{\lambda_3}$: Weights the prompt regularization term in Eq.~\eqref{eq:prompt_objective}, which constrains the magnitude of learned prompts to mitigate overfitting. We evaluate $\lambda_3\in\{$0, 0.01, 0.02, 0.03, 0.04$\}$ and use $\lambda_3=$~0.01 by default.
    \item $\boldsymbol{K}$: Determines the number of tokens retained by sparse attention in Eq.~\eqref{eq:sparse_token_attention}. We evaluate $K\in\{$8, 16, 32, 64, 128$\}$ and use $K=$~32 by default.
\end{itemize}
\section{Implementation Details}
\label{sec:imp_detail}
In this section, we provide implementation details of the proposed FlowGFM and baselines.

\subsection{Token Encoder Optimization}
\label{sec:token_objectives}
We provide the architectural design and objective formulations used to optimize the token encoder in Section~\ref{sec:tokenization}.

\textbf{Token Encoding and Reconstruction.}
The token encoder $\boldsymbol{\psi}$ uses two GCN layers~\cite{kipf2022semi} with ReLU, global mean pooling, and a linear projection. Its hidden and output dimensions are 128 and $d_\tau\!=\!$~256. Structural attributes $\mathbf r_\tau$ in Eq.~\eqref{eq:token_attributes} are used without normalization. A linear decoder
$\boldsymbol{\delta}_{\boldsymbol{\zeta}}(\mathbf h)
=\mathbf W_{\text{rec}}\mathbf h+\mathbf b_{\text{rec}}$
reconstructs them through:
\begin{equation}
\mathcal L_{\text{rec}}
=
\frac{1}{5|\mathcal B_{\text{tok}}|}
\sum_{\tau\in\mathcal B_{\text{tok}}}
\left\|
\boldsymbol{\delta}_{\boldsymbol{\zeta}}(\mathbf h_\tau)
-
\mathbf r_\tau
\right\|_2^2.
\label{eq:token_reconstruction}
\end{equation}

\textbf{Unsupervised Prototypes.}
Prototype coordinate $c_\tau^{\text{proto}}$ is obtained by $K$-means clustering over all source tokens. For a token $\tau$ extracted from $G_i^{\mathcal S}$, the clustering feature is:
\begin{equation}
\mathbf x_\tau^{\text{clu}}
=
\mathbf r_\tau
\Big\|
\frac{1}{|S_\tau|}
\sum_{v\in S_\tau}
\widetilde{\mathbf x}_{i,v}^{\mathcal S}.
\label{eq:prototype_clustering_feature}
\end{equation}
We use
$K_{\text{proto}}
=\min(\text{128},|\mathcal M_{\text{obs}}^{\mathcal S}|)$ without additional feature standardization.

\textbf{Contrastive Learning.}
For anchor $\tau_i\in\mathcal B_{\text{tok}}$, let $g_i$ denote its source-graph index. Its positive and negative sets are:
\begin{align}
\mathcal P_i
=
\big\{j\neq i\mid\;&
c_{\tau_i}^{\text{proto}}
=
c_{\tau_j}^{\text{proto}}\notag
\\
&\vee
\left(
g_i=g_j
\wedge
c_{\tau_i}^{\text{scale}}
=
c_{\tau_j}^{\text{scale}}
\right)\notag
\\
&\vee
\left(
g_i=g_j
\wedge
\left|
c_{\tau_i}^{\text{scale}}
-
c_{\tau_j}^{\text{scale}}
\right|=1
\right)
\big\},
\label{eq:positive_token_set}
\end{align}
\begin{equation}
\mathcal N_i
=
\left\{
j
\;\middle|\;
c_{\tau_i}^{\text{domain}}
\neq
c_{\tau_j}^{\text{domain}}
\right\}.
\label{eq:negative_token_set}
\end{equation}
The two sets are constructed independently, and a cross-domain token sharing the same prototype belongs to both.

Let $\operatorname{sim}_{ij}$ denote cosine similarity between $\mathbf h_{\tau_i}$ and $\mathbf h_{\tau_j}$:
\begin{align}
&a_i^{+}
=
\frac{1}{|\mathcal P_i|}
\sum_{j\in\mathcal P_i}
\exp\left(
\frac{\operatorname{sim}_{ij}}{t_{\text{con}}}
\right),
\\
&a_i^{-}
=
\frac{1}{|\mathcal N_i|}
\sum_{j\in\mathcal N_i}
\exp\left(
\frac{\operatorname{sim}_{ij}}{t_{\text{con}}}
\right),
\label{eq:token_pair_affinity}
\end{align}
where $t_{\text{con}}=$~0.1. The contrastive objective is:
\begin{equation}
\mathcal L_{\text{con}}
\!=\!
-\frac{1}{|\mathcal I|}
\sum_{i\in\mathcal I}
\log
\frac{a_i^{+}}
{a_i^{+}+a_i^{-}},
~
\mathcal I
\!=\!
\left\{
i\mid |\mathcal P_i|>0
\right\}.
\label{eq:token_contrastive}
\end{equation}

\textbf{Optimization.}
We utilize a mini-batch size of 64 and treat all cross-domain tokens within each batch as negatives. The token encoder and reconstruction decoder are jointly optimized for 10,000 epochs by Adam.

\subsection{Conditional Flow Implementation}
\label{sec:flow_implementation}

We detail the architecture, training, and numerical integration of the conditional flow in Section~\ref{sec:flow}.

\textbf{Condition Encoder.}
The domain, scale, and prototype identifiers in
$\mathbf c_\tau^{\text{str}}$ are represented by learnable embeddings of dimensions 32, 16, and 32, respectively.
Source and target conditions in
Eq.~\eqref{eq:flow_condition} and Eq.~\eqref{eq:target_flow_condition}
are implemented as:
\begin{equation}
\boldsymbol{\xi}_\tau
=
\boldsymbol{\gamma}
\left(
\mathbf e_\tau^{\text{str}}
\mathbin{\Vert}
\mathbf u_i^{\mathcal S}
\right),
\qquad
\boldsymbol{\xi}_{\ell,k}^{\mathcal T}
=
\boldsymbol{\gamma}
\left(
\mathbf e_{\ell,k}^{\text{str}}
\mathbin{\Vert}
\mathbf u^{\mathcal T}
\right),
\label{eq:conditioner_implementation}
\end{equation}
where $\mathbf e_{\ell,k}^{\text{str}}$ is the embedding of
$\mathbf c_{\ell,k}^{\text{str}}$.
Both $\mathbf u_i^{\mathcal S}$ and $\mathbf u^{\mathcal T}$ have
$d_{\text{ctx}}=$~128 dimensions.
The condition encoder $\boldsymbol{\gamma}$ is an MLP with dimensions
208$\rightarrow$128$\rightarrow$128 and a SiLU activation.

\textbf{Velocity Field.}
The velocity field is implemented as:
\begin{equation}
\mathbf v_{\boldsymbol{\omega}}
\left(
\mathbf z_s,
s,
\boldsymbol{\xi}_\tau
\right)
=
\operatorname{MLP}_{\boldsymbol{\omega}}
\left(
\mathbf z_s
\mathbin{\Vert}
s
\mathbin{\Vert}
\boldsymbol{\xi}_\tau
\right).
\label{eq:velocity_implementation}
\end{equation}
The token, condition, and hidden dimensions are $d_\tau=$~256, 128, and 512, respectively, yielding layer dimensions
385$\rightarrow$ 512$\rightarrow$512$\rightarrow$512$\rightarrow$256.
SiLU is applied after the first three layers.
The continuous time $s$ is concatenated directly as a scalar without additional encoding.

\textbf{Flow Training.}
Token embeddings $\mathbf h_\tau$ in
$\mathcal M_{\text{obs}}^{\mathcal S}$ are randomly shuffled into mini-batches of 64.
For each token, we independently sample
$s\sim\mathcal U(0,1)$ and
$\boldsymbol{\epsilon}\sim
\mathcal N(\mathbf 0,\mathbf I_{d_\tau})$
to construct the path in Eq.~\eqref{eq:token_flow_path}.
The condition encoder $\boldsymbol{\gamma}$ and velocity field
$\mathbf v_{\boldsymbol{\omega}}$ are jointly optimized using Adam with a learning rate of 10$^{-\text{4}}$ for 10,000 steps.
Target dataset is excluded from flow training, and
$\mathbf u_i^{\mathcal S}$ is from frozen GFM.

\textbf{Online Generation.}
For each retrieved
$\mathbf c_{\ell,k}^{\text{str}}$, we initialize:
\begin{equation}
\mathbf z_{\ell,k}^{(0)}
=
\boldsymbol{\epsilon}_{\ell,k},
\qquad
\boldsymbol{\epsilon}_{\ell,k}
\sim
\mathcal N(\mathbf 0,\mathbf I_{d_\tau}),
\end{equation}
and discretize Eq.~\eqref{eq:online_token_generation} using forward Euler integration:
\begin{equation}
\mathbf z_{\ell,k}^{(j+1)}
\!=\!
\mathbf z_{\ell,k}^{(j)}
\!+\!
\Delta s\,
\mathbf v_{\boldsymbol{\omega}}
\!\left(
\mathbf z_{\ell,k}^{(j)},
j\Delta s,
\boldsymbol{\xi}_{\ell,k}^{\mathcal T}
\right)\!,
~
\Delta s\!=\!\frac{1}{S_{\text{ode}}}.
\label{eq:euler_token_generation}
\end{equation}
We set $S_{\text{ode}}=$~20 and obtain:
\begin{equation}
\widehat{\mathbf h}_{\ell,k}^{\mathcal T}
=
\mathbf z_{\ell,k}^{(S_{\text{ode}})}.
\end{equation}
Each retrieved coordinate generates one token from a Gaussian initialization.
We use $\sum_{\ell\in\mathcal{K}} K_\ell=$~32 coordinates for each target task,
producing 32 tokens in $\mathcal{M}_{\mathrm{gen}}^{\mathcal{T}}$.

\subsection{Sparse-attentive Prompt Adaptation}
\label{sec:prompt_objective}

We provide the implementation of the sparse token selection, prompt generation, and regularization in Section~\ref{sec:fine-tuning}.

\textbf{Sparse Memory Attention.}
We use four attention heads to retrieve class-relevant contexts from $\mathcal M^{\mathcal T}$.
For head $r$, the score between class prototype $\mathbf h_k^{\mathcal T}$ and projected token
$\overline{\mathbf m}_j^{\mathcal T}
=\mathbf W_{\text{mem}}\mathbf m_j^{\mathcal T}$ is:
\begin{equation}
e_{kj}^{(r)}
=
\frac{
\left\langle
\mathbf W_Q^{(r)}\mathbf h_k^{\mathcal T},
\mathbf W_K^{(r)}\overline{\mathbf m}_j^{\mathcal T}
\right\rangle
}{
\sqrt{d_h/H}
},
\qquad H=4.
\label{eq:sparse_attention_score}
\end{equation}
Let $\mathcal J_k^{(r)}$ denote indices of top-$K$ scores. Attention weights:
\begin{equation}
\alpha_{kj}^{(r)}
=
\begin{cases}
\displaystyle
\frac{\exp(e_{kj}^{(r)})}
{\sum_{t\in\mathcal J_k^{(r)}}\exp(e_{kt}^{(r)})},
& j\in\mathcal J_k^{(r)},\\[7pt]
0, & \text{otherwise}.
\end{cases}
\label{eq:topk_attention_mask}
\end{equation}
Accordingly:
\begin{equation}
\mathbf o_k^{\mathcal T}
=
\mathbf W_O
\left[
\Bigg\|_{r=1}^{H}
\sum_{j=1}^{N_{\mathcal M}}
\alpha_{kj}^{(r)}
\mathbf W_V^{(r)}
\overline{\mathbf m}_j^{\mathcal T}
\right].
\label{eq:multihead_token_context}
\end{equation}
We set attention dropout to $0.1$ and use $K=$~32 by default.

\textbf{Prompt Generation and Adaptation.}
The prompt generator $\mathcal P_{\boldsymbol\Omega}$ is a two-layer MLP:
\begin{equation}
\mathbf p_k^{\text{tok}}
=
\mathbf W_2
\operatorname{ReLU}
\left(
\mathbf W_1
\left(
\mathbf h_k^{\mathcal T}
\mathbin{\Vert}
\mathbf o_k^{\mathcal T}
\right)
+\mathbf b_1
\right)
+\mathbf b_2.
\label{eq:prompt_generator_detail}
\end{equation}
Its dimensions are:
$2d_h\!\rightarrow\max(d_h/\text{2, 32})\!\rightarrow d_h$.
With $d_h\!=\!$~256, this becomes:
512$\rightarrow$128$\rightarrow$256.
One prompt is generated per target class.
For target instance $u$, prompt cross-attention uses
$\mathbf h_u^{\mathcal T}$ as query and
$\mathbf P_{\text{tok}}^{\mathcal T}$ as keys and values:
\begin{equation}
\mathbf c_u^{\mathcal T}
=
\operatorname{MultiHeadAttn}
\left(
\mathbf h_u^{\mathcal T},
\mathbf P_{\text{tok}}^{\mathcal T},
\mathbf P_{\text{tok}}^{\mathcal T}
\right),
\label{eq:prompt_cross_attention_detail}
\end{equation}
followed by:
\begin{equation}
\widetilde{\mathbf h}_u^{\mathcal T}
=
\mathbf W_F
\left(
\mathbf h_u^{\mathcal T}
\mathbin{\Vert}
\mathbf c_u^{\mathcal T}
\right).
\label{eq:prompt_fusion_detail}
\end{equation}
Four attention heads are used in this stage.

\textbf{Regularization.}
For support instance $u_i$, the predictive distribution is:
\begin{equation}
\pi_{ik}
=
\frac{
\exp\left(
\left\langle
\widetilde{\mathbf h}_{u_i}^{\mathcal T},
\widetilde{\mathbf h}_k^{\mathcal T}
\right\rangle/t
\right)
}{
\sum_{c=1}^{C^{\mathcal T}}
\exp\left(
\left\langle
\widetilde{\mathbf h}_{u_i}^{\mathcal T},
\widetilde{\mathbf h}_c^{\mathcal T}
\right\rangle/t
\right)
},
\label{eq:prompt_prediction_probability}
\end{equation}
where $t=1$.
The two regularizers in Eq.~\eqref{eq:prompt_objective} are:
\begin{align}
&\mathcal R_{\text{entro}}
\!=\!
-\frac{1}{m}
\!\sum_{i=1}^{m}
\sum_{k=1}^{C^{\mathcal T}}
\pi_{ik}\log\left(\!\pi_{ik}\!\right),
\\
&\mathcal R_{\mathbf p}
\!=\!
\frac{
\left\|
\mathbf P_{\text{tok}}^{\mathcal T}
\right\|_F^2
}{
C^{\mathcal T}d_h
}.
\label{eq:prompt_regularization}
\end{align}

Only $\boldsymbol\Omega$ is optimized using Adam, while the GFM backbone, token encoder, and flow model remain frozen.

\subsection{Hyper-parameters}
We provide hyper-parameter configurations in Table~\ref{tab:para}.

\begin{table}[!t]
\renewcommand{\arraystretch}{1.1}
  \centering
  \resizebox{\columnwidth}{!}{
  \setlength{\tabcolsep}{5pt}
      \begin{tabular}{
    >{\raggedright\arraybackslash}p{0.25\columnwidth}
    >{\raggedright\arraybackslash}p{0.43\columnwidth}
    >{\raggedright\arraybackslash}p{0.47\columnwidth}
  }
    \toprule
    \textbf{Stage} & \textbf{Hyper-parameter} & \textbf{Value} \\
    \midrule

    \multirow{12}[0]{*}{\makecell[l]{Pre-training\\(GFM)}}
      & Optimizer & Adam \\
      & Weight decay
      & \{1e$-$3, 1e$-$2\} \\
      & Learning rate
      & \{1e$-$5, 1e$-$4, 1e$-$3, 1e$-$2\} \\
      & Maximum epochs & 10,000 \\
      & Early-stop patience & 50 \\
      & Temperature $t$ & 1 \\
      & $\#$ Negative samples $K_{\text{neg}}$ & 50 \\
      & Weight $\lambda_1$
      & \{0.1, 0.3, 0.5, 0.7, 0.9\} \\
      & Aligned dimension $d$ & 64 \\
      & Hidden dimension $d_h$ & \{256, 512\} \\
      & Token dimension $d_\tau$ & \{256, 512\} \\
      & Entropy depth weight $\eta$ & 0.01 \\
    \midrule
    \multirow{10}[0]{*}{\makecell[l]{Pre-training\\(Token \& Flow)}}
      & Optimizer & Adam \\
      & Weight decay
      & \{1e$-$3, 1e$-$2\} \\
      & Learning rate
      & \{1e$-$5, 1e$-$4, 1e$-$3, 1e$-$2\} \\
      & Batch size & 64 \\
      & Maximum epochs & 10,000 \\
      & Velocity-field dimension & 512 \\
      & Context dimension $d_{\text{ctx}}$ & 128 \\
      & ODE solver & Explicit Euler \\
      & ODE steps $S_{\text{ode}}$ & 20 \\
      & $\#$ Generated tokens
      & 32 \\
    \midrule
    \multirow{13}[0]{*}{Fine-tuning}
      & Optimizer & Adam \\
      & Weight decay
      & \{1e$-$3, 1e$-$2\} \\
      & Learning rate
      & \{1e$-$5, 1e$-$4, 1e$-$3, 1e$-$2\} \\
      & Maximum epochs & \{100, 1,000\} \\
      & Early-stopp patience & \{20, 50\} \\
      & Target memory size $N_{\mathcal M}$
      & \{1, 2, 4, 8, 16, 32, 64, 128\} \\
      & Weight $\lambda_2$
      & \{0, 0.2, 0.4, 0.6, 0.8\} \\
      & Weight $\lambda_3$
      & \{0, 0.01, 0.02, 0.03, 0.04\} \\
      & Sparse retention $K$
      & \{$N_{\mathcal M}$,
        $\max(\text{1,}~\lfloor N_{\mathcal M}/\text{16}\rfloor)$,
        $\max(\text{1,}~\lfloor N_{\mathcal M}/\text{8}\rfloor)$,
        $\max(\text{1,}~\lfloor N_{\mathcal M}/\text{4}\rfloor)$,
        $\max(\text{1,}\lfloor N_{\mathcal M}/\text{2}\rfloor)$\} \\
      & Prompt dimension $d_h$ & \{128, 256, 512\} \\
    \bottomrule
    \end{tabular}
  }
  \caption{Hyper-parameter configurations.}
  \label{tab:para}
\end{table}

\subsection{Baseline Implementations}
We provide the baseline implementations with their respective licenses as follows.
\begin{itemize}[leftmargin=*]
    \item \texttt{GCN}~\cite{kipf2022semi}: \texttt{[MIT License]}\\
    \url{https://github.com/pyg-team/pytorch_geometric}.
    \item \texttt{GAT}~\cite{velickovic2017graph}: \texttt{[MIT License]}\\
    \url{https://github.com/pyg-team/pytorch_geometric}.
    \item \texttt{DGI}~\cite{velickovic2018deep}: \texttt{[MIT License]}\\ \url{https://github.com/PetarV-/DGI}.
    \item \texttt{InfoGraph}~\cite{sun2020infograph}: \texttt{[No License]}\\ \url{https://github.com/sunfanyunn/InfoGraph}.
    \item \texttt{DSSL}~\cite{xiao2022decoupled}: \texttt{[Apache-2.0 License]}\\
    \url{https://github.com/BUPT-GAMMA/OpenHGNN/blob/main/openhgnn/models/DSSL.py}.
    \item \texttt{GraphACL}~\cite{xiao2024simple}: \texttt{[No License]}\\
    \url{https://github.com/tengxiao1/GraphACL}.
    \item \texttt{GraphPrompt}~\cite{liu2023graphprompt}: \texttt{[No License]}\\
    \url{https://github.com/Starlien95/GraphPrompt}.
    \item \texttt{GPF}~\cite{fang2024universal}: \texttt{[MIT License]}\\
    \url{https://github.com/zjunet/GPF}.
    \item \texttt{UniPrompt} \cite{huang2026one}: \texttt{[MIT License]} \\
    \url{https://github.com/hedongxiao-tju/UniPrompt}.
    \item \texttt{GFT} \cite{wang2024gft}: \texttt{[MIT License]} \\
    \url{https://github.com/Zehong-Wang/GFT}.
    \item \texttt{SAMGPT}~\cite{yu2025samgpt}: \texttt{[No License]}\\
    \url{https://github.com/blue-soda/SAMGPT}.
    \item \texttt{GCOPE}~\cite{zhao2024all}: \texttt{[No License]}\\
    \url{https://github.com/cshhzhao/GCOPE}.
    \item \texttt{MDGFM} \cite{wang2025multi}: \texttt{[No License]}\\
    \url{https://github.com/wbkzwqtzw/MDGFM}.
    \item \texttt{RiemannGFM} \cite{sun2025riemanngfm}: \texttt{[MIT License]}\\
    \url{https://github.com/RiemannGraph/RiemannGFM}.
    \item \texttt{GRAVER} \cite{yuan2025graver}: \texttt{[MIT License]}\\
    \url{https://github.com/RingBDStack/GRAVER}.
    \item \texttt{GAUGE} \cite{sun2026common}: \texttt{[MIT License]}\\
    \url{https://github.com/RiemannGraph/GAUGE}.
\end{itemize}
For baselines, we use the hyper-parameter settings recommended in the original papers or official implementations. When these settings are unavailable or yield suboptimal performance, we tune the hyper-parameters to obtain the best results. For fairness, key settings, including hidden dimensions, network depth, and architectural components, are aligned with those of our method wherever applicable, so that performance differences primarily reflect model design rather than implementation choices.

\subsection{Hardware and Software Configurations}
\label{sec:config}
Experiments are conducted under the following environment:
\begin{itemize}[leftmargin=*]
    \item \textbf{Operating system:} Ubuntu 24.04 LTS.
    \item \textbf{CPU:} Intel(R) Xeon(R) Gold 6148 at 2.40\,GHz with 64\,GB DDR4 memory.
    \item \textbf{GPU:} NVIDIA Tesla A100 SXM4 with 40\,GB memory.
    \item \textbf{Software:} CUDA 12.6, Python 3.12, PyTorch\footnote{\url{https://github.com/pytorch/pytorch}} 2.6.0, and PyTorch Geometric\footnote{\url{https://github.com/pyg-team/pytorch_geometric}} 2.5.0.
\end{itemize}

\section{Related Work}
\label{sec:related_work_app}
This section reviews the literature most relevant to our work.

\subsection{Graph Foundation Models}
\label{sec:related_work_gfm_appendix}
Existing GFMs can be broadly categorized into GNN-based, LLM-based, and Hybrid GNN-LLM GFMs.

\textbf{GNN-based GFMs.}
GNN-based GFMs learn generalizable graph representations through task unification, cross-domain alignment, and efficient adaptation. GraphPrompt~\cite{liu2023graphprompt} and OFA~\cite{liu2024one} use subgraphs as unified learning instances. GFT~\cite{wang2024gft} and GIT~\cite{wang2025towards} further represent different tasks through tree-structured instances. Other studies improve model-level transferability through task-agnostic architectures. To handle heterogeneous graph domains, UniGraph~\cite{he2025unigraph} aligns node features in shared semantic spaces, whereas RiemannGFM~\cite{sun2025riemanngfm} focuses on transferable structural patterns. Prompt learning and prototype learning are also widely adopted for lightweight downstream adaptation.

\textbf{LLM-based GFMs.}
LLM-based GFMs serialize graph structures into language-compatible inputs and employ LLMs as graph predictors. InstructGLM~\cite{ye2024language} and QueryRAG~\cite{li2025large} describe graph attributes and neighborhoods using natural-language templates. InstructGLM performs instruction tuning for node classification, while QueryRAG supports parameter-free adaptation by incorporating retrieved graph contexts into prompts.

\textbf{Hybrid GNN-LLM GFMs.}
Hybrid GNN-LLM GFMs combine the structural representation capability of GNNs with the semantic reasoning capability of LLMs. These methods typically encode graph neighborhoods with a graph encoder and project the resulting representations into the token space of an LLM. LLaGA~\cite{chen2024llaga} constructs graph-aware tokens or prompts, while GraphTranslator~\cite{zhang2024graphtranslator} learns a translation interface between graph embeddings and textual representations. The two modalities can be aligned through supervised learning, self-supervised objectives, or graph-text contrastive learning.

However, existing GFMs largely encode transferable knowledge in model parameters, task-specific prompts, or finite retrieved contexts. An explicit and extensible token interface for organizing and adapting graph knowledge across unseen domains remains underexplored.

\subsection{Graph Tokenization and Discretization}
\label{sec:related_work_token_appendix}
Recent studies have increasingly explored graph tokenization and discretization as a unified paradigm for learning transferable discrete graph representations. Existing approaches can be broadly divided into three categories according to how graph tokens are constructed and utilized.

\textbf{Structure-based Graph Tokenization.}
Early graph tokenization methods directly treat predefined structural units, such as nodes, edges, neighborhoods, or subgraphs, as tokens, and inject connectivity information through structural or positional encodings. Representative methods include TokenGT~\cite{kim2022pure}, which represents nodes and edges as tokens, and NAGphormer~\cite{chennagphormer}, which constructs multi-hop neighborhood tokens. Although effective, these methods mainly rely on manually specified token units and are often coupled with particular graph architectures.

\textbf{Learnable Graph Tokenization.}
Recent studies learn graph tokens from data rather than defining them heuristically. In molecular graphs, Mole-BERT~\cite{xia2023mole} introduces a context-aware tokenizer, while SimSGT~\cite{liu2023rethinking} uses subgraph-level tokens for masked graph modeling. HIGHT~\cite{chen2025hierarchical} further constructs hierarchical atom-, motif-, and molecule-level tokens for molecule-language alignment. These studies highlight that token granularity and semantic abstraction are central to the quality of graph representations.

\textbf{Graph Discretization and Quantization.}
Another line of work maps continuous graph representations into discrete codebooks through vector quantization, residual quantization, soft assignment, or binary encoding. GQT~\cite{wang2025learning} learns hierarchical graph codes with residual vector quantization. SSQR~\cite{lin2025self} further converts knowledge graph representations into discrete codes that can be directly consumed by large language models. Similar ideas have also been applied to text-attributed graph transfer in STAG~\cite{bo2025quantizing}.

Overall, graph tokenization is evolving from manually defined structural units toward learned and reusable discrete vocabularies. However, existing tokenizers are still largely specialized for particular graph domains, such as molecular graphs, knowledge graphs, or text-attributed graphs, and their codewords are often difficult to interpret or transfer across tasks. This motivates more general graph tokenizers that can capture multi-granularity structures within a unified and transferable token space.

However, existing methods still organize graph semantics through finite token inventories or discrete codebooks. Such fixed support limits their ability to capture context-dependent semantics and extrapolate beyond observed graph domains.

\subsection{Graph Diffusion and Flow Models}
\label{sec:related_work_flow_appendix}
Graph diffusion and flow models are two major paradigms for graph generation, learning stochastic denoising processes or probability transport paths to model complex distributions.

\textbf{Discrete Graph Diffusion.}
Graph diffusion models generate graphs by reversing a predefined corruption process. Early score-based methods perturb continuous adjacency and feature representations, while recent methods directly model discrete node and edge states. DiGress~\cite{vignac2022digress} establishes a general discrete denoising framework, and CDGS~\cite{huang2023conditional} further incorporates structural information into reverse generation.

\textbf{Geometric and Latent Diffusion.}
Another line of work performs diffusion in geometry-aware or learned latent spaces. GeoLDM~\cite{xu2023geometric} generates 3D molecular structures in an equivariant latent space. HypDiff~\cite{fu2024hyperbolic} adopts hyperbolic latent diffusion to better capture hierarchical and non-Euclidean graph structures.

\textbf{Scalable and Continuous-time Diffusion.}
Recent studies improve scalability and continuous-time modeling. GraphMaker~\cite{ligraphmaker} decouples structure and attribute generation for large attributed graphs. DISCO~\cite{xu2024discrete} formulates discrete graph generation as a continuous-time Markov process. Despite these advances, diffusion models still require iterative and often costly sampling.

\textbf{Graph Flows and Flow Matching.}
Classical graph flow models, such as GraphDF~\cite{luo2021graphdf}, use invertible transformations for explicit likelihood modeling, but are restricted by invertibility and discrete graph structures. Recent work increasingly adopts flow matching, which learns transport dynamics without explicitly invertible architectures. CatFlow~\cite{eijkelboom2024variational} applies variational flow matching to categorical graphs, while DeFoG~\cite{qin2025defog} develops discrete flow matching for more efficient graph generation. Overall, diffusion and flow models are converging toward a unified probability-path perspective, with current research focusing on structural constraints, discrete-continuous modeling, scalability, and sampling efficiency.

However, existing diffusion and flow methods primarily target complete-graph generation or discrete graph states. Target-conditioned transport over continuous graph token embeddings for downstream adaptation remains largely unexplored.
\section{Limitations}
\label{sec:limitations}

The current study establishes graph token flow in a focused few-shot transfer setting, while several dimensions remain open for further examination.

\textbf{Task Formulation.}
The current adaptation mechanism is organized around class prototypes and class-specific token prompts, making it particularly suitable for discriminative node and graph classification.
Extending the framework to link prediction, graph regression, or structured generation would require token conditions and prompting interfaces that represent relations, continuous targets, or output structures rather than class identities alone.

\textbf{Domain Coverage.}
The evaluated datasets span citation, co-purchase, and web-link domains, but they are all static attributed graphs whose semantics are primarily associated with nodes and local topology.
Temporal, heterogeneous, and multimodal graphs may introduce time-dependent or relation-dependent token identities, providing a more demanding setting for evaluating whether a shared continuous token space remains coherent across changing graph schemas.

\textbf{Finite Token Budget.}
Although conditional flow extends token generation beyond the observed memory, each target task still accesses a finite set of retrieved coordinates and generated tokens.
Consequently, token coverage depends on how the available budget is distributed across structural scales and prototype regions, and rare or highly shifted target semantics may receive limited support.
Adaptive token allocation based on target novelty or predictive uncertainty could provide more effective coverage than a fixed generation budget.
\section{Future Work}
\label{sec:future_work}

\textbf{Task-generalized Token Interfaces.}
Future work could extend token conditioning beyond class prototypes to relations, continuous targets, and structured outputs for link prediction, regression, and graph generation.
A task-aware token interface could separate transferable graph semantics from task-specific output spaces, allowing these tasks to share a single token memory.

\textbf{Schema-aware and Dynamic Token Flow.}
Token semantics may depend on relation types, temporal states, or modalities.
Incorporating these conditions into structural coordinates could keep token trajectories comparable as graph schemas evolve.
This could enable transfer across heterogeneous, temporal, molecular, knowledge, and multimodal graphs within a shared token space.

\textbf{Adaptive Token-space Expansion.}
Future work could use target novelty, predictive uncertainty, and memory coverage to determine where and how many tokens to generate.
The model could allocate additional trajectories to underrepresented scales or prototype regions and stop generation once semantic coverage is sufficient.
Combining adaptive generation with continual memory consolidation could expand token coverage while limiting redundancy and preserving previously acquired graph knowledge.

\end{document}